%% file: main.tex
\documentclass[10pt,letterpaper]{article}
\expandafter\providecommand\csname MateriaFontPath\endcsname{fonts/}
\usepackage{amsmath,amssymb,mathtools,latexsym}
\usepackage[letter,amaranth,titleblock]{materia}
\usepackage{graphicx,booktabs,array,tabularx,longtable}
\usepackage{enumitem}
\usepackage{authblk}
\usepackage{orcidlink}
\usepackage[numbers,sort&compress]{natbib}
\usepackage{hyperref}
\usepackage{flafter}
\input{assets/lab-commands.tex}

\input{components}
\input{template-compat}
\newcolumntype{Y}{>{\raggedright\arraybackslash}X}

\expandafter\providecommand\csname cmtbg\endcsname[2]{\gdef\lccmtauthor{#2}\begingroup\color{blue!55!black}}
\expandafter\providecommand\csname cmted\endcsname[1]{\endgroup\footnote{\textbf{Comment (\lccmtauthor):} #1}}
\expandafter\providecommand\csname cmtrpl\endcsname[3]{\par\textbf{Reply (#2):} #3}
\expandafter\providecommand\csname addbg\endcsname[2]{\begingroup\color{green!45!black}}
\expandafter\providecommand\csname added\endcsname{\endgroup}
\expandafter\providecommand\csname delbg\endcsname[2]{\begingroup\color{red!60!black}}
\expandafter\providecommand\csname deled\endcsname{\endgroup}
\expandafter\providecommand\csname revbg\endcsname[2]{\begingroup\color{orange!70!black}}
\expandafter\providecommand\csname reved\endcsname{\endgroup}

\materiametadata{El Agente Creativo. The Many Ways an Idea Begins.}{Zijian Zhang, Jérôme F. Gonthier, Kouhei Nakaji, Alex Zook, Al\'an Aspuru-Guzik, Varinia Bernales}{Scientific idea generation with coding agents}

\title{\\ El Agente Creativo: The Many Ways an Idea Begins }

\author[2,7,9]{Zijian Zhang}
\author[9]{Jérôme F. Gonthier}
\author[9]{Kohei Nakaji}
\author[9]{Alex Zook}
\author[1,2,3,4,5,6,7,8,9,*]{Al\'an Aspuru-Guzik\,\orcidlink{0000-0002-8277-4434}}
\author[1,2,6,*]{Varinia Bernales\,\orcidlink{0000-0002-8446-7956}}
\affil[1]{\addressCHEM}
\affil[2]{\addressCS}
\affil[3]{\addressMSE}
\affil[4]{\addressCHEMENG}
\affil[5]{\addressMEDICALSCI}
\affil[6]{\addressAC}
\affil[7]{\addressVECTOR}
\affil[8]{\addressCIFAR}
\affil[9]{\addressNVIDIA}
\affil[*]{Correspondence: varinia@bernales.org and alan@aspuru.com}

\date{December 2026}
\begin{document}

\makeatletter\twocolumn[{\@twocolumnfalse % title and abstract across both columns; closed below the abstract
\maketitle

\begin{abstract}
An autonomous research agent should not only automate established workflows: it should also propose research ideas on its own.
When one agent handles both ideation and implementation, should it write the ideas itself or direct separate calls to write them? We introduce \agentname{} to study this division of work.
In \agentname{}, a coding agent runs ideation as a campaign: it commissions each idea from a separate \writer{} call that starts with fresh context, and it adapts directions and literature searches to population-level feedback. The controller cannot author or edit ideas, rank the final portfolio, or invoke selection; an external selector chooses the finalists.
To assess idea quality, we ask language-model judges to choose between two finalists, one from each method. We report the preference rate minus 50\% in percentage points (pp).
When each method produces the same number of ideas, independent writing was preferred to writing and self-selection by a single coding agent ($+33.3$ to $+43.2$~pp across model families).
\agentname{} was preferred to a baseline that simply generates four times as many raw ideas (120 vs. 30) ($+23.2$~pp), and to a fixed pipeline that commits its directions before generation ($+16.0$~pp).
Our findings suggest that autonomous research agents should delegate the development of individual ideas to independent writers and use feedback on the growing pool to decide what to explore next.
\end{abstract}

% Declare the overview floats early so readers see them on pages 2 and 3.
\vspace{1.2em}}]\makeatother % closes the full-width title block opened above \maketitle
\begin{figure*}[!t]
  \centering
  \includegraphics[width=\textwidth]{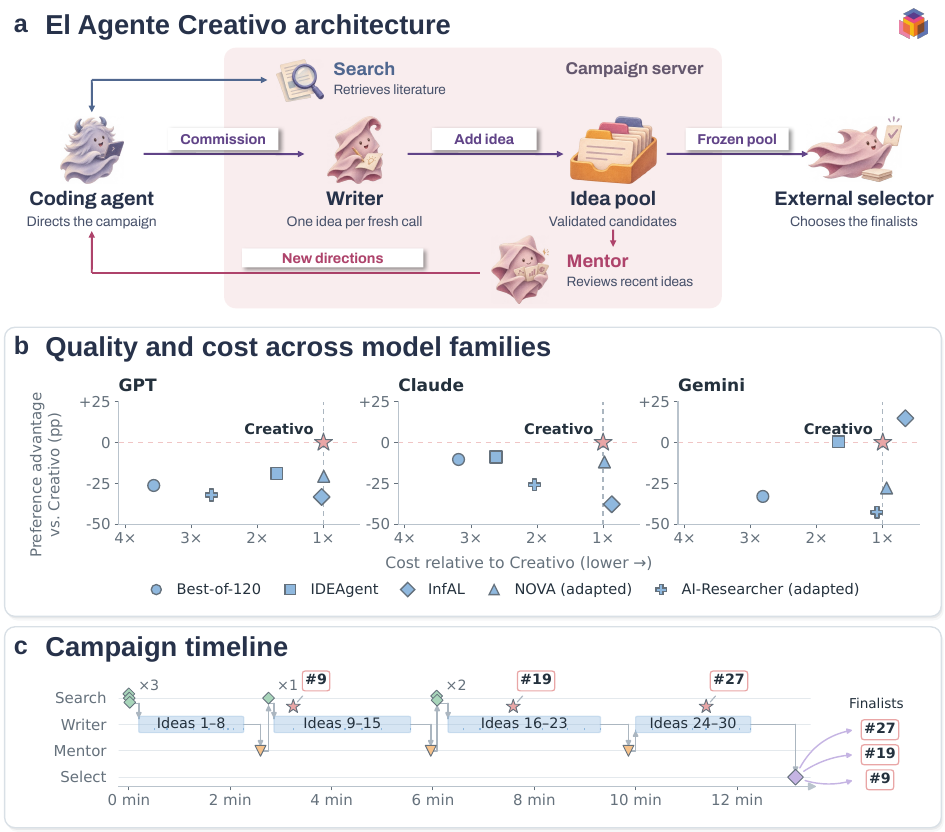}
  \caption{Campaign control: architecture, performance, and execution. (a) A coding agent directs fresh-context \writers{} through a campaign server, with \searchtool{} and automatic \mentor{} feedback. Final selection is independent. (b) Each point is one comparison method, placed by its preference advantage against \agentname{} (percentage points, pp, vertical) and its generation cost divided by \agentname{}'s generation cost (horizontal, decreasing to the right). Higher and farther right indicate greater preference advantage and lower cost. Positive values favor the plotted comparator. Red stars mark \agentname{}'s reference at $1\times$ cost and 0~pp. Blue shapes identify comparators. Points retain their paired contexts and \agentname{} configurations (no-\searchtool{} against IDEAgent and InfAL). External methods are not compared directly. (c) The first presampled GPT campaign in machine learning (ML). Bands show elapsed writing phases, with search and \mentor{} events on separate rows. The selector's finalist ideas are marked by stars.}
  \label{fig:campaign-server}
\end{figure*}

\begin{table*}[!t]
  \centering
  \scriptsize
  \setlength{\tabcolsep}{3pt}
  \renewcommand{\arraystretch}{1.12}
  \caption{Independent writing and campaign control compared with direct authorship, a larger fixed pool, a fixed pipeline, and prior ideation systems. Each row compares two systems. Preference advantage is the preference rate minus 50\% (percentage points, pp, range $-50$ to $+50$), and positive values favor the first-named system. \agentname{} disables \searchtool{} against IDEAgent and InfAL. Each w/ column gives the generation model family and not a competing method. Mean weights model families equally. Brackets give context-bootstrap confidence intervals (CIs), which retain shared-context dependence across families (Appendix~\ref{app:context-uncertainty}). Bold estimates favor the first-named system and have bootstrap intervals entirely above zero. Authorship controls appear in Table~\ref{tab:capability-policy}. Cost ratio is the first system's recorded token cost divided by the second's (lower is cheaper), with ranges spanning families.}
  \label{tab:main-results}
  \begin{tabularx}{\linewidth}{@{}Yrrrrr@{}}
    \toprule
    & \multicolumn{4}{c}{Preference advantage (pp) [CI]} & \multicolumn{1}{c}{Resource} \\
    \cmidrule(lr){2-5}\cmidrule(l){6-6}
    Comparison & w/ GPT & w/ Claude & w/ Gemini & Mean & Cost ratio $\downarrow$ \\
    \midrule
    \multicolumn{6}{l}{\emph{Research question 1: Should a coding agent write the ideas itself?}} \\
    \midrule
    Best-of-30 over Single-Agent-30 & \shortstack[r]{$\mathbf{+33.3}$\\$[+26.2, +40.1]$} & \shortstack[r]{$\mathbf{+43.2}$\\$[+39.5, +46.6]$} & \shortstack[r]{$\mathbf{+34.9}$\\$[+28.1, +41.4]$} & \shortstack[r]{$\mathbf{+37.1}$\\$[+33.7, +40.3]$} & 2.400--5.500 \\
    \addlinespace[3pt]
    Best-of-8 over Single-Agent-30 & \shortstack[r]{$\mathbf{+22.7}$\\$[+13.7, +31.2]$} & \shortstack[r]{$\mathbf{+42.6}$\\$[+38.0, +46.3]$} & \shortstack[r]{$\mathbf{+37.0}$\\$[+30.6, +42.9]$} & \shortstack[r]{$\mathbf{+34.1}$\\$[+30.9, +37.7]$} & 0.605--1.402 \\
    \midrule
    \multicolumn{6}{l}{\emph{Full system: campaign control versus direct authorship}} \\
    \midrule
    \agentname{} over Single-Agent-30 & \shortstack[r]{$\mathbf{+44.4}$\\$[+39.3, +48.5]$} & \shortstack[r]{$\mathbf{+43.3}$\\$[+38.5, +47.4]$} & \shortstack[r]{$\mathbf{+46.7}$\\$[+42.2, +49.6]$} & \shortstack[r]{$\mathbf{+44.8}$\\$[+42.2, +47.3]$} & 2.864--7.719 \\
    \midrule
    \multicolumn{6}{l}{\emph{Research question 2: Does adapting directions improve on generating more or on planning ahead?}} \\
    \midrule
    \agentname{} over Best-of-120 & \shortstack[r]{$\mathbf{+26.3}$\\$[+13.7, +35.6]$} & \shortstack[r]{$+10.4$\\$[+0.0, +20.4]$} & \shortstack[r]{$\mathbf{+33.0}$\\$[+26.7, +39.3]$} & \shortstack[r]{$\mathbf{+23.2}$\\$[+16.7, +28.9]$} & 0.280--0.355 \\
    \addlinespace[3pt]
    \agentname{} over fixed pipeline & \shortstack[r]{$\mathbf{+13.6}$\\$[+5.6, +21.6]$} & \shortstack[r]{$+11.1$\\$[-3.7, +27.2]$} & \shortstack[r]{$\mathbf{+23.5}$\\$[+18.5, +27.8]$} & \shortstack[r]{$\mathbf{+16.0}$\\$[+9.3, +22.6]$} & 0.991--1.110 \\
    \midrule
    \multicolumn{6}{l}{\emph{{Research question 4: How does the resulting architecture compare with prior ideation systems?}}} \\
    \midrule
    \agentname{} over IDEAgent & \shortstack[r]{$\mathbf{+18.9}$\\$[+5.6, +31.5]$} & \shortstack[r]{$\mathbf{+8.9}$\\$[+3.3, +14.8]$} & \shortstack[r]{$-0.4$\\$[-10.0, +10.4]$} & \shortstack[r]{$\mathbf{+9.1}$\\$[+1.8, +16.3]$} & 0.381--0.599 \\
    \addlinespace[3pt]
    \agentname{} over InfAL & \shortstack[r]{$\mathbf{+33.3}$\\$[+25.9, +40.4]$} & \shortstack[r]{$\mathbf{+37.8}$\\$[+29.3, +45.2]$} & \shortstack[r]{$-14.8$\\$[-24.4, -4.1]$} & \shortstack[r]{$\mathbf{+18.8}$\\$[+15.4, +22.5]$} & 0.972--1.521 \\
    \addlinespace[3pt]
    \agentname{} over NOVA (adapted) & \shortstack[r]{$\mathbf{+20.7}$\\$[+11.1, +30.4]$} & \shortstack[r]{$\mathbf{+11.9}$\\$[+0.4, +22.2]$} & \shortstack[r]{$\mathbf{+27.8}$\\$[+18.5, +36.3]$} & \shortstack[r]{$\mathbf{+20.1}$\\$[+11.8, +27.4]$} & 1.004--1.061 \\
    \addlinespace[3pt]
    \agentname{} over AI-Researcher (adapted) & \shortstack[r]{$\mathbf{+32.1}$\\$[+21.6, +40.1]$} & \shortstack[r]{$\mathbf{+25.9}$\\$[+17.3, +34.0]$} & \shortstack[r]{$\mathbf{+42.6}$\\$[+34.6, +48.8]$} & \shortstack[r]{$\mathbf{+33.5}$\\$[+28.2, +37.9]$} & 0.371--0.918 \\
    \bottomrule
  \end{tabularx}
\end{table*}

\section{Introduction}

\begin{flushright}
\begin{minipage}{0.72\linewidth}\raggedleft
\emph{In its own way, this book is many books, but above all it is two books.}\\[2pt]
Julio Cort\'azar, \emph{Rayuela, “Tablero de dirección"}
\end{minipage}
\end{flushright}

In Rayuela, Julio Cort\'azar offers the reader two paths through a single novel. The order in which the chapters are read changes which connections come into view. Scientific ideas can begin in much the same way. Two researchers may start from the same observation and, by connecting it to different findings in the literature, arrive at distinct hypotheses. How the exploration is organized can shape which ideas emerge.

Large language models (LLMs) now enable end-to-end scientific agents that generate ideas, execute experiments, and write manuscripts \citep{lu2026aiscientist,yamada2025aiscientistv2,lange2026agenticscientist,novelseek2025,weng2024cycleresearcher,schmidgall2025agentlab}.
LLM-based coding agents are a building block of this effort, supporting both open-ended research loops and scientific tool development \citep{liu2026solpi,zhang2026researcharena,zhang2026forjador}.
OpenAI reports sustained coding-agent research loops inside its own research organization \citep{openai2026researchacceleration}.
Coding agents can also be asked to draft and then test research ideas, as in the goal mode of Codex and Claude Code \citep{openai2026codexgoals,anthropic2026claudecodegoal}. As they take on more of the research process, the quality of the ideas they generate becomes increasingly important.

We study how the organization of idea generation affects the quality of ideas produced with a coding agent. We examine whether the agent writes ideas itself or directs separate model calls that write them, how it uses literature and feedback, and whether it adapts its directions as ideas arrive. We investigate these choices through four research questions (RQs):
\begin{itemize}
  \item \textbf{Should a coding agent write the ideas itself? (RQ1)} We compare direct authorship in a single coding-agent session with independent writing in separate model conversations. We then test whether selection, paper order, or candidate-pool size explains any difference in judged idea quality.
  \item \textbf{Does adapting directions improve on generating more or on planning ahead? (RQ2)} We compare adaptive direction of independent writers with generating four times as many raw ideas before filtering (120 vs. 30) and with a fixed pipeline that commits all directions before generation.
  \item \textbf{How do literature search and population feedback affect idea quality? (RQ3)} We remove each component, separately and together, and measure the change in preference. We also test whether passing an earlier idea to an independent writer for rewriting improves the idea quality.
  \item \textbf{How does the resulting architecture compare with prior ideation systems? (RQ4)} We compare it with four prior systems under shared criteria and judges.
\end{itemize}

We develop \agentname{}, an environment for idea-generation \emph{campaign control}. A coding agent, the controller, directs separate LLM calls (\writers{}) through a campaign server. Each \writer{} starts from a fresh context---a new model conversation that inherits neither the controller's conversation nor any earlier \writer{}'s messages---and writes one idea. The controller chooses the scientific direction and literature for each commission and may explicitly supply earlier ideas as references. It calls \searchtool{} to retrieve literature and receives automatic \mentor{} reports on the growing population to inform subsequent commissions. An external selector chooses the finalists. This architecture lets us vary how ideas are produced and how the controller uses information during a campaign.

Figure~\ref{fig:campaign-server} shows the architecture, the preference and cost comparisons, and an example campaign.
We evaluate Codex/GPT, Claude Code/Claude, and Pi/Gemini~\citep{zechner2026pi} across eighteen research contexts in machine learning, physics, and computational chemistry.
Across our reported comparisons, \agentname{}'s finalists are preferred in aggregate to those of a single coding agent, a larger fixed pool, a fixed pipeline, and four prior ideation systems (Table~\ref{tab:main-results}). Sections~\ref{sec:method} and~\ref{sec:results} present the design and the experimental findings.

We make three contributions:

\begin{itemize}
  \item {We show that finalists from fresh-context \writers{} are preferred to those written and selected by coding agents across three harness--model pairings (Best-of-30: $+33.3$ to $+43.2$~pp across families; Table~\ref{tab:main-results}).}
  \item We implement a campaign server that separates control, idea authorship, and idea selection, allowing coding agents to direct fresh-context \writers{} through a shared interface (Codex, Claude Code, and Pi).
  \item We evaluate scientific ideation across three model families and three research domains. We compare \agentname{} with IDEAgent, InfAL, and adapted versions of NOVA and AI-Researcher under shared judging criteria. Controlled comparisons test how authorship, campaign strategy, literature search, population feedback, and rewriting affect which ideas judges prefer (Tables~\ref{tab:main-results} and~\ref{tab:capability-policy}).
\end{itemize}

\section{Related Work}

\paragraph*{Agents for scientific research.}
Across fields, research agents support different parts of research, from hypothesis development to computation, laboratory control, and reporting \citep{feng2026agentic, zhang2026molecular}.
The AI Scientist and AI Scientist-v2 integrate code generation, experiment execution, analysis, and manuscript writing \citep{lu2026aiscientist,yamada2025aiscientistv2}.
In biomedicine, Co-Scientist and Robin develop hypotheses with laboratory follow-up \citep{gottweis2026coscientist,ghareeb2026robin}.
In computational chemistry and quantum simulation, agents automate scientific workflows \citep{zou2025elagente,perezsanchez2026quntur,gustin2025cuantico,gustin2026agente,calderon2026reducing,bai2026grafico}.
General-purpose coding agents form one part of this landscape: \cinzelname{El Agente Forjador} uses them to build, validate, and reuse scientific tools \citep{zhang2026forjador}.
As coding agents take on scientific work, measuring and improving the quality of the ideas they propose complements evaluating their execution capabilities.

\paragraph*{Scientific ideation systems.}
Scientific ideation systems differ in how they develop individual ideas and how they organize exploration across candidates.
SCIMON retrieves scientific inspirations and iteratively refines ideas \citep{wang2024scimon}, while Scideator recombines facets of existing papers \citep{radensky2024scideator}; Idea-Catalyst focues interdisciplinary inspirations by extracting cross-domain insights \citep{kargupta2026ideacatalyst}.
Critique provides another route to improvement: ResearchAgent uses reviewing agents to refine proposals \citep{baek2025researchagent}, and InfAL applies adversarial feedback during inference \citep{guo2025infal}. Deep Ideation uses a scientific concept network to refine an idea \citep{zhao2025deepideation}, while Evolving Idea Graphs edits the claims and relations within a proposal \citep{dong2026eig}. Execution-aware budgeted refinement has also been studied \citep{zhang2026budgeted}.
These methods organize the development of a candidate, from its source material to its revision.

Other design choices concern how a system explores and selects among multiple candidates.
AI-Researcher uses independent sampling followed by deduplication and ranking \citep{si2024llmideas}.
NOVA couples parent-specific retrieval plans with iterative expansion and diversity selection \citep{hu2025nova}, Co-Scientist synthesizes feedback across hypotheses \citep{gottweis2026coscientist}, and IDEAgent maintains an archive through quality-diversity search \citep{gumma2026ideagent}. FlowPIE uses feedback on candidate ideas to guide literature retrieval and evolves the resulting population through selection, crossover, and mutation \citep{wang2026flowpie}. EvoGens formulates idea generation as population-based heuristic search \citep{li2026evogens}.
Role specialization can also organize the process: IdeaScientist's orchestrator schedules gap finding, innovation, and report writing, and revisits earlier stages when needed \citep{ideascientist2026v1}.
Population feedback and adaptive orchestration are thus established in ideation systems; what has not been tested is the role a general-purpose coding agent should take within them.

\section{Method}
\label{sec:method}

\agentname{} takes a scientific goal, an initial literature packet of paper titles and abstracts, and idea-quality criteria.
It builds a population of candidate ideas and selects a final portfolio from it.
Each idea states a central claim, why it matters, why it is non-obvious, and a distinguishing prediction.
The design assigns two responsibilities to different parts: developing an individual claim, and deciding which directions the population explores.

\paragraph*{Campaign overview.}
In \agentname{}, a \emph{campaign} is a sequence of writing commissions directed by a coding-agent controller (Figure~\ref{fig:campaign-server}a).
\writers{} with fresh context develop the candidates, the \mentor{} gives population-level feedback, \searchtool{} retrieves literature, and an external selector chooses the finalists.
Each idea that passes format validation joins the population available to the controller. These outputs count toward the campaign budget whatever their judged quality, while failed calls do not.
Once the output budget is reached, the population is frozen for final selection.
The selector ranks the full candidate pool under the shared criteria and identifies ideas that repeat a central claim, mechanism, or question.
It then chooses the strongest finalists, with at most one from each group of such ideas.
The controller, \writers{}, \mentor{}, and selector share the same preset criteria.

\paragraph*{Campaign control.}
The controller keeps the campaign's interaction history. It inspects the generated ideas and the \mentor{} feedback to decide what to commission next.
A commission is a request to a \writer{}. It comprises a directive that identifies a scientific direction, a literature packet, and optional prior ideas as conceptual references.
Before commissioning a \writer{}, the controller may search for additional literature and revise the packet.
Its instructions encourage probing several conceptual regions before concentrating calls on a promising direction, but fix no branching schedule.
Directives name scientific tensions or opportunities and do not dictate complete ideas, and \writers{} may reject or reframe them.
The controller cannot author or edit candidates, rank the final portfolio, or invoke final selection.

\paragraph*{Writing, mentoring, and inspiration.}
Each \writer{} receives the goal, the criteria, the commission directive, and the packet abstracts in shuffled order, all in a fresh context, and returns one candidate.
The \writer{} inherits neither the controller's conversation nor any hidden state from earlier \writer{} calls.
At configured output milestones, the \mentor{} automatically reviews up to 20 recent ideas. It identifies recurring claims, conventional approaches, and gaps between claims and predictions, and suggests possible directions.
The controller decides how to use this feedback.
The controller can call \searchtool{} to retrieve papers from a fixed domain dataset. It chooses which retrieved papers enter a revised packet, and \writers{} receive their full abstracts.

\paragraph*{Campaign server.}
The server runs outside the coding agent's sandbox and exposes a Hypertext Transfer Protocol (HTTP) interface that different coding-agent clients can use.
Candidate storage and model calls therefore stay outside the agent's editable workspace, where the server enforces role boundaries and action budgets.
The server maintains the candidates and packet versions and executes \writer{}, \mentor{}, and \searchtool{} calls.
It keeps a durable record of every call, independent of the client's conversation, which supports trace reconstruction and protocol auditing (Appendix~\ref{app:traces}).

\section{Experimental Setup}
\label{sec:experiments}

The main experiments evaluate selected ideas through blinded pairwise comparisons. Each method submits three finalists for each research context.
A held-out judge compares every cross-arm pair in both presentation orders, which gives 18 ballots when both methods submit three finalists. The judges are GPT-5.6 Sol/high for the GPT family \citep{openai2026gpt56}, Claude Opus~5/adaptive-high for the Claude family \citep{anthropic2026opus5}, and Gemini~3.8 Flash/high for the Gemini family \citep{deepmind2026gemini38}; these evaluation calls are held out from generation and selection, and for Gemini, generation and evaluation use the same model at different effort settings. The judge compares the underlying research ideas, not the polish of their proposals, against five weighted criteria in prompt: conceptual novelty (30\%), potential scientific importance (30\%), non-obviousness and surprise (20\%), generativity (15\%), and basic plausibility (5\%) (Appendix~\ref{app:judge-rubric}).

\subsection{Tasks and shared contexts}

We study ideation for machine learning, physics, and computational chemistry. Each domain has a fixed dataset of paper titles and abstracts (Appendix~\ref{app:corpora}).
The ML dataset contains 10,093 papers from the 2026 editions of the International Conference on Learning Representations (ICLR) and the AAAI Conference on Artificial Intelligence (AAAI). The physics and chemistry datasets contain 12,031 and 11,712 papers, drawn primarily from OpenAlex: the physics papers cover atomic, molecular, optical, and condensed-matter physics, and the chemistry papers span six subfields. The OpenAlex papers are 2020--2023 research articles in the top citation decile of their subfield and year, with abstract-availability and review filters.
We sampled six source papers per domain uniformly without replacement from the papers with embeddings.
Each source paper was combined with its 24 nearest embedding neighbors and shuffled. In the main shared-task comparisons, the source identity and position, the similarity scores, and the neighbor ranks were hidden from every method and selector. The native-scale NOVA stress test instead provides both arms with the explicitly identified target paper (Appendix~\ref{app:nova-native-scale}).
Each combination of the domain's configured research goal with one such 25-paper packet defines a research context. The six packets per domain give 18 presampled contexts in a fixed order within each domain, and the main shared-task comparisons draw their contexts from this set; the official IDEAgent-topic evaluation uses a separate topic set.

\paragraph*{Models, roles, and campaign configuration.}
We use one coding-agent program (\emph{harness}) per model family: Codex/GPT, Claude Code/Claude, and Pi/Gemini. The experiments therefore do not separate harness effects from model effects.
Within each family, one model serves as controller, \writers{}, \mentor{}, and selector: GPT-5.6 Terra/high \citep{openai2026gpt56}, Claude Sonnet~5/adaptive-high \citep{anthropic2026sonnet5}, or Gemini~3.8 Flash/low \citep{deepmind2026gemini38}.
Full \agentname{} produces 30 successful \writer{} outputs, with 25-paper packets, one to six \searchtool{} calls, and automatic \mentor{} reports at outputs 8, 15, and 23. Capability variants keep the restrictions on the controller's authorship.

Unless stated otherwise, the methods within each comparison share the initial packet, the domain requirement, the generation model, the idea-quality criteria (Appendix~\ref{app:judge-rubric}), and the held-out judge.

\subsection{Evaluation and cost}

\paragraph*{Selection and judge inputs.}
Independently generated pools use \agentname{}'s external selection policy. Single-Agent-30 and the external pipelines keep their declared selectors (IDEAgent shortfall handling is in Appendix~\ref{app:comparison-scope}).
The held-out judge receives the domain requirement, the criteria, and two candidate outputs.

\paragraph*{Aggregation and uncertainty.}
We report the preference advantage: the percentage of pairwise judgments that favor a method, minus 50\%, expressed in pp.
We compute the rate within each context, count exact ties as one-half, and average equally across contexts before subtracting 50 percentage points.
A value of zero means equal preference, and positive values favor the first-named arm unless stated otherwise.
Contexts are the independent units, and the mirrored ballots are repeated measurements within them.
All confidence intervals (CIs) in this paper are descriptive 95\% percentile bootstrap intervals, and brackets after an estimate denote a CI. For the preference-advantage comparisons we used 100,000 draws stratified by domain, and we resampled shared contexts jointly across families when estimating their mean.
Appendix~\ref{app:context-uncertainty} specifies the topic- and paper-pair units of the complementary evaluations.

\paragraph*{Cost accounting.}
We compare recorded token costs with a fixed weighting of uncached input, cached input, and output tokens, and not with currency prices (Appendix~\ref{app:detailed-results}).
The sum excludes held-out judging.
For the selector-only comparison, both arms include the same frozen candidate-pool generation cost plus their own selector costs.

\paragraph*{Judge evaluation.}
We also evaluate the judges on published papers transcribed into idea format, pairing papers from different publication categories (Appendix~\ref{app:judge-evaluation}).
The held-out judges preferred the higher-tier paper in 53.3\%--83.0\% of judgments across twelve family--comparison cells, and eleven of the twelve cells have pair-bootstrap intervals that exclude 50\%.
We also confirmed the consistency of judges with different LLMs (Appendix~\ref{app:cross-family-judge}).

\subsection{Authorship versus independent writing (RQ1)}

\paragraph*{Direct authorship.}
Single-Agent-30 runs one coding agent that writes 30 ideas and selects three. It uses no delegated \writers{}, \searchtool{}, \mentor{}, or external selector.
We evaluate three types of coding agents across all 18 contexts: the Codex command-line interface (CLI) v0.153.4 with Terra/high, Claude Code v2.1.261 with Sonnet~5/high, and Pi with Gemini~3.8 Flash/low. Appendices~\ref{app:agent-environments}--\ref{app:authorship-prompts} give execution details and prompts.
Best-of-30 instead generates 30 independent ideas with the corresponding model, reshuffling the common paper packet for each call, and uses an external selector to choose three finalists.
The two arms match in successful output count. They differ in authorship, selection policy, and realized token cost.
We also compare Single-Agent-30 with full \agentname{} on 15 contexts per family, reusing both methods' existing finalists.

\paragraph*{Authorship controls.}
Three controls distinguish candidate production from selection and input order. The common-selector control applies the same external selector to both frozen 30-idea pools. The matched-paper-order control also regenerates Best-of-30 with the coding agent's paper order. Best-of-8 tests a smaller independent pool: the same external selector chooses three finalists from the first eight successful independent candidates, which are compared with Single-Agent-30's original finalists.
A selector-only control gives the coding agent and the external selector the same anonymous Best-of-30 pool and asks each to choose three finalists; an idea paired with itself counts as a tie. All these controls use 18 research contexts per model family.
A further six-context diagnostic applies the same common selector to 20-idea pools, one written in a single Pi session and one by fresh-context \writers{}, and the independent pool again provides the preferred finalists (Appendix~\ref{app:authorship}).

\subsection{Campaign control (RQ2)}

\paragraph*{Larger fixed pool.}
A larger fixed pool is a simple alternative to adaptive campaign control: it increases the number of candidates available for selection without directing generation.
We compare full \agentname{}'s 30-output campaigns with Best-of-120, which uses the same \writer{} model and external selector.
The comparison uses the first five presampled contexts per domain, 15 shared contexts per family.
The fixed pool uses \writer{} calls at the corresponding family's generation-effort setting. Each call receives the initial packet with reshuffled papers and receives no prior ideas and no campaign feedback.

\paragraph*{Fixed pipeline.}
To test whether adapting directions during generation improves on planning them in advance, a controller-policy study compares full \agentname{} with a \emph{fixed pipeline} on three contexts per domain, or nine per model family.
The fixed pipeline commits all 30 \writer{} directions and \searchtool{} actions before generation and never adapts. It retains the three automatic \mentor{} calls at outputs 8, 15, and 23, but cannot revise its precommitted directions, searches, or packet revisions in response to their feedback. Their recorded token usage is included in its cost.
Both policies use the same budget of 30 successful \writer{} outputs, the same six-call \searchtool{} cap, and the same external selector.

\subsection{Capabilities (RQ3) and prior systems (RQ4)}

\paragraph*{Capability variants.}
On five contexts per domain and model family, we cross \searchtool{} and \mentor{} availability in a $2\times2$ design. Search-enabled arms require at least one query, so the intervention is an exercised \searchtool{} capability and not mere tool access.
Every arm produces 30 successful \writer{} outputs and three finalists.
A separate delegated-rewrite variant lets the controller pass an earlier candidate and a scientific rewrite brief to a fresh \writer{}. At least one rewrite is required and further allocation is discretionary. Rewrites enter the population as new candidates within the same 30-output budget, so they reallocate \writer{} outputs and do not add to them.

\paragraph*{External comparisons.}
We compare IDEAgent, InfAL, NOVA (adapted), and AI-Researcher (adapted) on the first five contexts per domain and family, three for AI-Researcher, that pass prespecified generation and provenance checks before judging. Contexts follow the presampled order, and the next context replaces an invalid run (Appendix~\ref{app:comparison-scope}).
IDEAgent keeps its released ten-seed archive and refinement procedure \citep{gumma2026ideagent}, and InfAL keeps its three Generator--Optimizer--Discriminator lineages for at most ten rounds \citep{guo2025infal}. Neither has retrieval, so their \agentname{} comparators also disable \searchtool{}.
NOVA (adapted) retains iterative planning and retrieval at a 30-candidate scale, and not at the native $15\!\rightarrow\!405\!\rightarrow\!100$ population \citep{hu2025nova}.
AI-Researcher (adapted) generates 30 seeds, and not the published 4,000, and retains deduplication, proposal expansion, and its native five-round tournament \citep{si2024llmideas}.
Each adapted system and its paired \agentname{} arm use the same fixed search dataset.

\paragraph*{Second evaluation track.}
A complementary track applies IDEAgent's official evaluator to each system's native output format on the 15 official IDEAgent topics, with ten outputs per method and topic. \agentname{}'s compact idea records and IDEAgent's proposals are each scored on five axes: non-obviousness, soundness, mechanism clarity, feasibility, and significance (Appendix~\ref{app:ideagent-evaluator}).

\paragraph*{Native-scale stress test.}
In a three-context GPT/ML stress test at NOVA's native population scale, NOVA keeps its released planning, retrieval, and selection pipeline, while \agentname{} scales to 100 \writer{} outputs and nine \mentor{} reports.
A uniform sample of \agentname{}'s outputs, matched to NOVA's candidate count after deduplication, enters the tournament without \agentname{}'s final selector (Appendix~\ref{app:nova-native-scale}).

\section{Results}
\label{sec:results}
\subsection{Direct authorship versus independent writing}
\label{sec:results-authorship}

\noindent\textbf{Finding 1.} Independent writing kept its advantage over direct authorship when selection and paper order were controlled, which places the observed gap on the candidate-production side.
At equal output count, Best-of-30's finalists were preferred to those written and self-selected by one coding agent (Single-Agent-30), although independent writing used more recorded computation (Table~\ref{tab:main-results}).

% Declare the ablation float early to keep it near the Results discussion.

\begin{table*}[!t]
  \centering
  \scriptsize
  \setlength{\tabcolsep}{4pt}
  \caption{Authorship and capability controls. Each row compares two systems. Preference advantage is the preference rate minus 50\% in percentage points, and positive values favor the first-named system. Full denotes full \agentname{}. Neither denotes the variant without \searchtool{} or \mentor{}. Each w/ column gives the generation model family. Mean weights model families equally. Cost ratio is the first system's recorded token cost divided by the second's (lower is cheaper), with ranges spanning families. Selector-comparison costs include the common candidate pool's generation cost. Capability intervals appear in Appendix~\ref{app:context-uncertainty}.}
  \label{tab:capability-policy}
  \begin{tabularx}{\linewidth}{@{}Yrrrrr@{}}
    \toprule
    & \multicolumn{4}{c}{Preference advantage (pp)} & \multicolumn{1}{c}{Resource} \\
    \cmidrule(lr){2-5}\cmidrule(l){6-6}
    Comparison & w/ GPT & w/ Claude & w/ Gemini & Mean & Cost ratio $\downarrow$ \\
    \midrule
    \multicolumn{6}{l}{\emph{Research question 1: Does selection or paper order explain the authorship gap?}} \\
    \midrule
    {Best-of-30 over Single-Agent-30 (common selector)} & $+35.8$ & $+39.8$ & $+31.8$ & $+35.8$ & 2.228--4.787 \\
    {Best-of-30 over Single-Agent-30 (common selector + matched paper order)} & $+35.2$ & $+44.1$ & $+28.7$ & $+36.0$ & 1.044--3.049 \\
    Coding-agent selector over external selector & $+11.4$ & $+2.5$ & $+1.9$ & $+5.2$ & 1.023--1.177 \\
    \midrule
    \multicolumn{6}{l}{\emph{Research question 3: How do literature search and population feedback affect idea quality?}} \\
    \midrule
    {Full over no \searchtool{}} & $+6.7$ & $-4.8$ & $+10.4$ & $+4.1$ & 1.003--1.097 \\
    {Full over no \mentor{}} & $+13.0$ & $+1.1$ & $+11.5$ & $+8.5$ & 0.993--1.094 \\
    {Full over neither} & $+22.6$ & $+1.9$ & $+24.1$ & $+16.2$ & 1.024--1.171 \\
    {Full over delegated rewrite} & $+1.5$ & $+2.6$ & $-0.7$ & $+1.1$ & 0.937--0.990 \\
    \bottomrule
  \end{tabularx}
\end{table*}

\paragraph*{The advantage survived a common selector, matched paper order, and a smaller pool.}
The independent-writing advantage remained when a common external selector chose the finalists from both pools, and when paper order was matched as well (Table~\ref{tab:capability-policy} and Appendix~\ref{app:domain-results}).
Reducing the independent pool to its first eight candidates still left it preferred to Single-Agent-30, with a mean preference advantage of $+34.1$~pp $[+30.9, +37.7]$.
Summed recorded costs were near parity across all contexts and families (Best-of-8/Single-Agent-30: $0.944\times$).
Cross-family judges preferred independent writing for both Best-of-30 and Best-of-8 over Single-Agent-30 in every evaluated generation family, with magnitudes that varied (Appendix~\ref{app:cross-family-judge}).

\paragraph*{Coding-agent selection was competitive with external selection.}
Given the same independently written pools, coding-agent selection was competitive with external selection and had a positive mean preference advantage (Table~\ref{tab:capability-policy}).
The external selector is therefore not necessary for selection quality: given the same strong pool, the coding agent selects about as well.

\paragraph*{Keeping earlier ideas in the conversation gave no general benefit.}
A separate control compared two 20-idea pools produced with the same model and selector: one author retained earlier ideas in its conversation, and the other started a new conversation for each idea.
Retaining earlier ideas gave no general preference benefit and produced heterogeneous domain outcomes, so the control does not establish conversation history as the cause of the authorship gap (Appendix~\ref{app:authorship}).

\paragraph*{Direct-Agent-3 won a small control when judged as a portfolio.}
In a six-context control without selection, Direct-Agent-3 uses one Pi session to write three ideas. Its candidates lose pairwise comparisons against Separated-Agent-3 (three fresh Pi sessions, one idea each) and \writer{}-3 (three fresh \writer{} calls, one idea each), but its complete unselected three-idea portfolios are preferred to both (Appendix~\ref{app:authorship}).

\paragraph*{The full system was preferred to direct authorship in every family.}
With the agent directing \writers{} (Section~\ref{sec:method}), \agentname{}'s finalists were preferred to Single-Agent-30's in every family.
The preference advantage was $+44.4$~pp for GPT, $+43.3$~pp for Claude, and $+46.7$~pp for Gemini, with a family-equal mean of $+44.8$~pp $[+42.2, +47.3]$ over 15 contexts per family (Table~\ref{tab:main-results}).
All 15 context majorities in each family favored \agentname{} (Appendix~\ref{app:detailed-results}).
\agentname{} used 2.864--7.719$\times$ Single-Agent-30's recorded token cost, so the two are compared at equal output count and not at equal cost.

\subsection{Campaign control versus a larger pool and a fixed pipeline}
\label{sec:results-campaign}

\noindent\textbf{Finding 2.} Adaptive campaign control had an aggregate preference advantage over both a larger fixed pool and a fixed pipeline that commits its directions in advance.
Against Best-of-120, \agentname{}'s family-equal mean preference advantage was $+23.2$~pp $[+16.7, +28.9]$ over 15 shared contexts per family, and \agentname{} spent 0.280--0.355$\times$ Best-of-120's recorded cost (Table~\ref{tab:main-results}).
The fixed pipeline tests a different alternative: planning all directions before any candidate is observed.
Its disadvantage at the same output count (family-equal mean $+16.0$~pp $[+9.3, +22.6]$ in favor of \agentname{}) suggests that an up-front plan does not substitute for revising directions as ideas accumulate (Table~\ref{tab:main-results} and Appendix~\ref{app:fixed-pipeline}).
These comparisons suggest that adapting what to generate next can be more valuable than increasing how much to generate.

\paragraph*{Late commissions supplied half of the finalists, and retrieval came early.}
Across the 18 GPT campaigns, ideas commissioned after the third \mentor{} report accounted for 23.3\% of candidates but half of the finalists (27 of 54).
Of 89 \searchtool{} calls, 53 occurred before the first \mentor{} report and only two after the third.
By that stage, the controller can draw on a larger pool of ideas, literature retrieved earlier, and accumulated \mentor{} feedback to choose subsequent directions (Figure~\ref{fig:campaign-server}c and Appendix~\ref{app:traces}).

\subsection{Component ablations}
\label{sec:results-components}

\noindent\textbf{Finding 3.} Population-level feedback improved campaign control in aggregate, while retrieval had model-dependent effects and delegated rewriting gave no clear gain (Table~\ref{tab:capability-policy}).
Full \agentname{} had a mean preference advantage of $+16.2$~pp $[+9.1, +22.7]$ over the variant with neither \mentor{} nor \searchtool{}.
Removing \mentor{} alone also reduced aggregate preference: full \agentname{} had an advantage of $+8.5$~pp $[+0.7, +15.7]$, although the Claude estimate is close to zero (Appendix~\ref{app:context-uncertainty}).
Population-level feedback therefore contributes beyond literature access, while removing both components does not isolate their individual effects.

Removing either component alone produced a smaller aggregate preference gap than removing both.
The gap after removing \searchtool{} and the effect of delegated rewriting remain uncertain, with both mean intervals including zero (Appendix~\ref{app:context-uncertainty}).
A variant in which the controller requests \mentor{} feedback is reported in Appendix~\ref{app:free-mentor}.
These results favor targeted support for choosing directions over indiscriminately expanding the controller's action set.

\subsection{Comparison with prior systems}
\label{sec:results-external}

\noindent\textbf{Finding 4.} Under shared contexts, criteria, and judges, \agentname{} was preferred in aggregate to all four prior systems, although not in every model family.
Its advantage over NOVA (adapted) appeared in every family, with a family-equal mean of $+20.1$~pp, as did its advantage over AI-Researcher (adapted), with a family-equal mean of $+33.5$~pp.
With GPT and Claude generations, preferences favored \agentname{} over IDEAgent and InfAL.
With Gemini generations, InfAL was preferred and the difference against IDEAgent was near zero (Table~\ref{tab:main-results}, Figure~\ref{fig:campaign-server}b, Appendix~\ref{app:domain-results}).

\paragraph*{IDEAgent's evaluator showed a tradeoff, and at NOVA's native scale \agentname{} was still preferred.}
In IDEAgent's native evaluation, \agentname{} scored higher on significance after expansion into proposals but lower on soundness by 1.52 points and on mechanism clarity by 1.41 points, on its 0--9 scale (Appendix~\ref{app:ideagent-evaluator}).
The shared idea-quality criteria and the proposal evaluator therefore reward different strengths.
A deliberately NOVA-favorable native-scale stress test still favored \agentname{} on all three GPT/ML contexts at roughly one-tenth of NOVA's generation cost (Appendix~\ref{app:nova-native-scale}).
A diversity audit of the raw pools is reported in Appendix~\ref{app:generation-diversity}.

\section{Limitations}
\label{sec:limitations}

\paragraph*{The best division of work depends on the research objective.}
Our criteria reward perceived novelty and potential importance, which differ from correctness and research success \citep{si2024llmideas}.
Novelty judgments also depend on prior work \citep{shahid2025novelty}, yet our judges evaluate outputs without retrieving literature or executing proposals. ScholarEval retrieves prior work to assess an idea’s soundness and contribution \citep{moussa2025scholareval}, while OpenNovelty compares a paper’s contribution claims with earlier work to assess novelty \citep{zhang2026opennovelty}.
The cross-judge and publication-tier checks test consistency and sensitivity to publication proxies.
They do not test agreement with scientists, whose hypothesis ratings can differ from model ratings \citep{bao2026imagination}. In an NLP study, expert ratings fell more from proposal to completed project for LLM-generated ideas than for ideas written by researchers \citep{si2025ideationgap}.
Two other evaluations go against the main comparisons: the lower soundness and mechanism clarity under IDEAgent's evaluator (Section~\ref{sec:results-external}), and the reversal when complete portfolios are judged (Section~\ref{sec:results-authorship}).
Preferences over complete idea sets can therefore differ from preferences over individual ideas.

\paragraph*{Independent writing changes more than memory.}
Separating writers also changes information sharing, task instructions, and the execution environment.
It could reduce dependence on existing directions, but it could also forgo building on earlier insights.
The controls of Section~\ref{sec:results-authorship} hold the model, the selector, and the paper order fixed, and its conversation-history control shows no clear aggregate effect of retaining earlier ideas.
The same controls show that the coding agent selects about as well as the external selector from an independently written pool, so the external selector is not necessary for selection quality.

\paragraph*{Inspiration comes only from abstracts.}
The main experiments begin with 25 titles and abstracts from a related literature neighborhood, and retrieved evidence is also abstract-based.
We include no dedicated gap-finding stage, whereas prior systems separate problem or gap identification from proposal development \citep{baek2025researchagent,ideascientist2026v1}.
Our ideas may therefore build on gaps already articulated in the supplied abstracts.
Discovering and substantiating a gap in the broader literature is a distinct research problem from developing an idea around one, and we do not test it.
We also do not test other input formats, such as experimental results, debugging and profiling logs, or multimodal observations.
These sources could reveal failed predictions, computational bottlenecks, or unexpected phenomena that abstracts omit, and could open different directions for ideation.
They could also change what the controller needs from \searchtool{} and \mentor{}: interpreting anomalies and choosing follow-up experiments instead of finding literature gaps.

\section{Conclusion \& Outlook}

Our experiments support a division of labor in scientific ideation: fresh-context calls write the candidates, and a coding agent directs the campaign.
In the tested systems, ideas from \writers{} are preferred to those authored by coding agents.
Building on this separation, \agentname{} is preferred in aggregate to direct authorship, a larger fixed pool, a fixed pipeline, and the four prior ideation systems under shared criteria.
Component ablations show a positive aggregate contribution from population-level mentoring, model-dependent effects for search, and no clear benefit from delegated rewriting.
Our results suggest that, for goal-driven research agents, including those operating in goal mode, deciding what to investigate deserves explicit design and evaluation alongside the ability to sustain execution.

We suggest three future research directions.
The first direction is to follow the generated ideas through execution and test whether the ideas that judges prefer at the proposal stage also lead to better research outcomes.
The second is training: agents already learn from self-generated tasks and environments \citep{kimiteam2026kimik3,wei2025selfplayswerl,cai2026mlautoresearch}; the fresh ideas generated here could serve as good seeds for generating new tasks for training language models and improve their generalizability.
The third is to test whether training a coding agent on ideas from independent writers improves the ideas it proposes itself and the results it obtains when it implements them in goal mode.

\section*{Acknowledgments}

We acknowledge the long-standing contributions of the \href{https://matter.toronto.edu/}{Matter Lab}, and especially of the El Agente team (\href{https://www.elagente.ca}{www.elagente.ca}).
Z.Z. acknowledges support from NSERC Discovery grant (RGPIN-2020-05634).
A.A.-G. thanks Anders G. Fr{\o}seth for his generous support.
A.A.-G. also acknowledges the generous support of Natural Resources Canada and the Canada 150 Research Chairs program.
V.B. and A.A.-G. acknowledge the University of Toronto's Acceleration Consortium, which receives funding from the CFREF-2022-00042 Canada First Research Excellence Fund.
This material is based upon work supported by the Defense Advanced Research Projects Agency (DARPA) under Agreement No.~HR0011-26-3-E146.
This material is also based upon work supported by the Defense Advanced Research Projects Agency (DARPA) under Agreement No.~HR0011-26-2-E022.
This work was also supported by the AI2050 program of Schmidt Sciences.
Approved for public release; distribution is unlimited.

\paragraph*{Competing interests.}
The authors declare no competing interests.

\paragraph*{AI assistance.}
AI assistants were used to assist with manuscript writing and code development.

\clearpage

\bibliographystyle{unsrtnat}
\bibliography{references}

\clearpage
\onecolumn\appendix % one column: the appendices hold wide tables and one long table

\section{Comparison details}
\label{app:detailed-results}

\paragraph*{Token-cost measure.}
We measure recorded token cost in output-token equivalents (OTE), computed as $(I+0.1C+6O)/6$, where $I$, $C$, and $O$ are the uncached input, cached input, and output tokens. OTE is a normalized token count, not a price in currency. Appendix~\ref{app:comparison-scope} gives the rules for reasoning tokens and for calls with missing usage.

\subsection{Uncertainty estimation}
\label{app:context-uncertainty}

All confidence intervals (CIs) are descriptive 95\% percentile bootstrap intervals from 100,000 draws, with no adjustment for multiple comparisons. Paired observations stay together in every draw. The resampling unit is the research context for preference-advantage comparisons and diversity, the official topic for IDEAgent score differences, and the matched paper pair for the publication-tier judge evaluation. Because the units differ, interval widths are not comparable across these metrics.

Tables~\ref{tab:context-uncertainty} and~\ref{tab:rq3-uncertainty} reanalyze frozen comparisons; no new generation, selection, or judging was run. For preference-advantage comparisons, we resample contexts within each domain, keep all mirrored ballots of a context together, and compute the context-equal preference advantage with ties worth one-half. We subtract 50 percentage points from both endpoints of the preference-rate interval and do not rerun the bootstrap. Per-family intervals keep the domain sample sizes. When we estimate the mean over families, shared contexts use the same draws in every family.

The contexts of the fixed pipeline, IDEAgent, InfAL, and NOVA comparisons overlap only partly across model families. For their family-equal means, we resample the union of contexts within each domain and carry all available family outcomes of a context together. Each draw averages the observed contexts within each family and domain, with the original domain weights and equal family weights. Missing outcomes are not imputed, so the number of contexts per family varies across draws. A draw with an empty family--domain cell is replaced, until 100,000 draws are retained.

The intervals describe variation among the observed contexts. They do not include the variation from rerunning generation or from choosing another judge, they do not correct selection bias, and nominal coverage is not established at these sample sizes.

\begin{table*}[t]
  \centering
  \small
  \setlength{\tabcolsep}{5pt}
  \caption{Context-bootstrap intervals for preference advantage (pp), favoring the first system named, for GPT, Claude, and Gemini. The number of contexts per family is 18 for Best-of-30 over Single-Agent-30, 15 for \agentname{} over Single-Agent-30 and over Best-of-120, and nine for \agentname{} over fixed pipeline.}
  \label{tab:context-uncertainty}
  \begin{tabularx}{\linewidth}{@{}Yrrr@{}}
    \toprule
    Comparison & GPT & Claude & Gemini \\
    \midrule
    Best-of-30 over Single-Agent-30 & $[+26.2, +40.1]$ & $[+39.5, +46.6]$ & $[+28.1, +41.4]$ \\
    \agentname{} over Single-Agent-30 & $[+39.3, +48.5]$ & $[+38.5, +47.4]$ & $[+42.2, +49.6]$ \\
    \agentname{} over Best-of-120 & $[+13.7, +35.6]$ & $[+0.0, +20.4]$ & $[+26.7, +39.3]$ \\
    \agentname{} over fixed pipeline & $[+5.6, +21.6]$ & $[-3.7, +27.2]$ & $[+18.5, +27.8]$ \\
    \bottomrule
  \end{tabularx}
\end{table*}

To align Best-of-120 coverage across families, the main analysis uses the first five presampled contexts per domain, chosen by index and not by outcome. On the full 18 GPT contexts, the preference advantage is $+25.9$~pp $[+15.1, +34.6]$ and the \agentshortname{}/Best-of-120 cost ratio is 0.2800; on the aligned 15-context set they are $+26.3$~pp and 0.2801. For Claude, the intervals for Best-of-120 and for fixed pipeline include zero, so its positive point estimates do not establish a clear advantage.

Table~\ref{tab:rq3-uncertainty} gives the same intervals for RQ3 and RQ4. The mean intervals keep the dependence among shared contexts and do not require every context to appear in every family. Each IDEAgent context has equal weight, including contexts where native finalist shortfalls give fewer ballots. The external intervals are conditional on generation-valid inclusion and keep the NOVA resource-policy amendment described in Appendix~\ref{app:comparison-scope}.

\begin{table*}[t]
  \centering
  \small
  \setlength{\tabcolsep}{4pt}
  \caption{Context-bootstrap intervals for preference advantage (pp) in the RQ3 and RQ4 comparisons, favoring \agentname{}, for GPT, Claude, Gemini, and their mean. The number of contexts is 15 per family, except nine for AI-Researcher. The mean intervals keep the dependence among shared contexts, including partly overlapping sets.}
  \label{tab:rq3-uncertainty}
  \begin{tabularx}{\linewidth}{@{}Yrrrr@{}}
    \toprule
    Comparator & GPT & Claude & Gemini & Mean \\
    \midrule
    No \searchtool{} & $[-5.9, +19.3]$ & $[-14.8, +4.8]$ & $[-2.6, +22.2]$ & $[-1.9, +10.0]$ \\
    No \mentor{} & $[+5.2, +20.7]$ & $[-10.4, +12.2]$ & $[-1.1, +24.1]$ & $[+0.7, +15.7]$ \\
    Neither & $[+10.7, +33.3]$ & $[-9.3, +13.0]$ & $[+14.8, +33.0]$ & $[+9.1, +22.7]$ \\
    Delegated rewrite & $[-11.5, +14.4]$ & $[-8.9, +12.2]$ & $[-8.5, +7.0]$ & $[-6.3, +8.1]$ \\
    \midrule
    IDEAgent & $[+5.6, +31.5]$ & $[+3.3, +14.8]$ & $[-10.0, +10.4]$ & $[+1.8, +16.3]$ \\
    InfAL & $[+25.9, +40.4]$ & $[+29.3, +45.2]$ & $[-24.4, -4.1]$ & $[+15.4, +22.5]$ \\
    NOVA (adapted) & $[+11.1, +30.4]$ & $[+0.4, +22.2]$ & $[+18.5, +36.3]$ & $[+11.8, +27.4]$ \\
    AI-Researcher (adapted) & $[+21.6, +40.1]$ & $[+17.3, +34.0]$ & $[+34.6, +48.8]$ & $[+28.2, +37.9]$ \\
    \bottomrule
  \end{tabularx}
\end{table*}

\subsection{Domain-level pairwise results}
\label{app:domain-results}

\begin{table*}[t]
  \centering
  \footnotesize
  \setlength{\tabcolsep}{3.5pt}
  \caption{External comparisons behind Table~\ref{tab:main-results}, by domain. Preference advantage (pp) favors \agentname{}. IDEAgent, InfAL, and NOVA use five valid contexts per domain and family; AI-Researcher uses three. Cost ratio is \agentname{} cost divided by comparator cost (lower is cheaper).}
  \label{tab:external-detail}
  \begin{tabularx}{\linewidth}{@{}Ylrrrrr@{}}
    \toprule
    Comparator & Family & ML & Physics & Chem. & Overall & Cost ratio $\downarrow$ \\
    \midrule
    \multicolumn{7}{c}{\emph{No search in either arm}} \\
    \midrule
    IDEAgent & GPT & $+26.7$ & $+27.8$ & $+2.2$ & $+18.9$ & 0.586 \\
    IDEAgent & Claude & $+23.3$ & $-6.7$ & $+10.0$ & $+8.9$ & 0.381 \\
    IDEAgent & Gemini & $+38.9$ & $-12.2$ & $-27.8$ & $-0.4$ & 0.599 \\
    InfAL & GPT & $+33.3$ & $+30.0$ & $+36.7$ & $+33.3$ & 0.972 \\
    InfAL & Claude & $+34.4$ & $+35.6$ & $+43.3$ & $+37.8$ & 1.151 \\
    InfAL & Gemini & $+0.0$ & $-24.4$ & $-20.0$ & $-14.8$ & 1.521 \\
    \midrule
    \multicolumn{7}{c}{\emph{Shared search access}} \\
    \midrule
    NOVA (adapted) & GPT & $+35.6$ & $+15.6$ & $+11.1$ & $+20.7$ & 1.004 \\
    NOVA (adapted) & Claude & $+16.7$ & $+4.4$ & $+14.4$ & $+11.9$ & 1.020 \\
    NOVA (adapted) & Gemini & $+26.7$ & $+28.9$ & $+27.8$ & $+27.8$ & 1.061 \\
    AI-Researcher (adapted) & GPT & $+50.0$ & $+25.9$ & $+20.4$ & $+32.1$ & 0.371 \\
    AI-Researcher (adapted) & Claude & $+44.4$ & $+29.6$ & $+3.7$ & $+25.9$ & 0.490 \\
    AI-Researcher (adapted) & Gemini & $+46.3$ & $+46.3$ & $+35.2$ & $+42.6$ & 0.918 \\
    \bottomrule
  \end{tabularx}
\end{table*}

IDEAgent keeps up to three native qualified finalists per context; every other comparison uses three finalists per arm. The AI-Researcher evaluation covers nine contexts per family, each with 18 mirrored ballots, which gives 162 ballots per family.

\paragraph*{Full-system comparison with Single-Agent-30.}
The first five contexts per domain give 15 matched contexts per family and 270 mirrored ballots per family. Both sides reuse their frozen native three-finalist portfolios, and the evaluation adds no generation or selection calls. \agentname{} wins 255 ballots for GPT, 252 for Claude, and 261 for Gemini, with no ties.
\begin{table*}[t]
  \centering
  \small
  \caption{Full \agentname{} over Single-Agent-30, with 15 contexts per family. Preference advantage (pp) favors \agentname{}. In every family, \agentname{} wins the majority in all 15 contexts. Cost ratio is \agentname{} cost divided by Single-Agent-30 cost (lower is cheaper).}
  \label{tab:creativo-single-direct}
  \begin{tabularx}{\linewidth}{@{}Yrrrrr@{}}
    \toprule
    Family / harness & ML & Physics & Chem. & Overall & Cost ratio $\downarrow$ \\
    \midrule
    GPT / Codex & $+47.8$ & $+43.3$ & $+42.2$ & $+44.4$ & 2.864 \\
    Claude / Claude Code & $+43.3$ & $+46.7$ & $+40.0$ & $+43.3$ & 5.889 \\
    Gemini / Pi & $+42.2$ & $+47.8$ & $+50.0$ & $+46.7$ & 7.719 \\
    \bottomrule
  \end{tabularx}
\end{table*}
Costs include failed controller attempts and recovered sessions, each counted once. These comparisons match the output count of the systems and do not match their resources.

\begin{table*}[t]
  \centering
  \footnotesize
  \caption{Best-of-30 over Single-Agent-30, on 18 contexts per family. Preference advantage (pp) favors Best-of-30. In the common-selector rows, both frozen 30-idea pools are reselected by the same external selector, and the recorded authoring sessions are kept. In the matched-order row, the frozen Single-Agent-30 pool is kept and the same selector is applied to a fresh Best-of-30 pool, generated with every \writer{} receiving the coding agent's fixed paper order. Cost ratio is Best-of-30 cost divided by Single-Agent-30 cost (lower is cheaper). The cost of an independent pool includes generation and the relevant selector.}
  \label{tab:single-agent-detail}
  \begin{tabularx}{\linewidth}{@{}llYrrrrr@{}}
    \toprule
    Harness & Family & Control & ML & Physics & Chem. & Overall & Cost ratio $\downarrow$ \\
    \midrule
    Codex & GPT & Native self-selection & $+33.3$ & $+36.1$ & $+30.6$ & $+33.3$ & 2.400 \\
      & GPT & Common selector & $+40.7$ & $+42.6$ & $+24.1$ & $+35.8$ & 2.228 \\
      & GPT & + matched paper order & $+41.7$ & $+38.0$ & $+25.9$ & $+35.2$ & 1.044 \\
    \addlinespace
    Claude Code & Claude & Native self-selection & $+35.2$ & $+45.4$ & $+49.1$ & $+43.2$ & 4.421 \\
      & Claude & Common selector & $+25.0$ & $+45.4$ & $+49.1$ & $+39.8$ & 3.656 \\
      & Claude & + matched paper order & $+38.0$ & $+47.2$ & $+47.2$ & $+44.1$ & 2.520 \\
    \addlinespace
    Pi & Gemini & Native self-selection & $+48.1$ & $+38.0$ & $+18.5$ & $+34.9$ & 5.500 \\
      & Gemini & Common selector & $+39.8$ & $+43.5$ & $+12.0$ & $+31.8$ & 4.787 \\
      & Gemini & + matched paper order & $+32.4$ & $+38.0$ & $+15.7$ & $+28.7$ & 3.049 \\
    \bottomrule
  \end{tabularx}
\end{table*}

\begin{table*}[t]
  \centering
  \scriptsize
  \setlength{\tabcolsep}{3.5pt}
  \caption{Selection and reduced-pool controls on the same 18 contexts per family. The agent-selector advantage (pp) compares the coding agent's three choices from the frozen Best-of-30 pool with the external selector's three choices from that pool; pairs that share a candidate count as ties. The Best-of-8 advantage (pp) compares externally selected finalists from the first eight independent candidates with the frozen Single-Agent-30 finalists. W/T/L gives the contexts won, tied, and lost by the first-named arm. Cost ratio is Best-of-8 cost divided by Single-Agent-30 cost (lower is cheaper).}
  \label{tab:authorship-controls}
  \begin{tabularx}{\linewidth}{@{}Ylrrrrr@{}}
    \toprule
    Harness & Domain & \shortstack{Agent-selector\\advantage (pp)} & W/T/L & \shortstack{Best-of-8\\advantage (pp)} & W/T/L & Cost ratio $\downarrow$ \\
    \midrule
    Codex (GPT) & ML & $+10.2$ & 4/0/2 & $+17.6$ & 5/0/1 & 0.264 \\
      & Physics & $+16.7$ & 6/0/0 & $+27.8$ & 5/1/0 & 0.811 \\
      & Chemistry & $+7.4$ & 3/2/1 & $+22.7$ & 4/0/2 & 0.764 \\
      & Overall & $+11.4$ & 13/2/3 & $+22.7$ & 14/1/3 & 0.605 \\
    \addlinespace
    Claude Code & ML & $+8.3$ & 3/2/1 & $+40.7$ & 6/0/0 & 0.749 \\
      & Physics & $-2.8$ & 2/2/2 & $+46.3$ & 6/0/0 & 1.487 \\
      & Chemistry & $+1.9$ & 2/1/3 & $+40.7$ & 6/0/0 & 1.192 \\
      & Overall & $+2.5$ & 7/5/6 & $+42.6$ & 18/0/0 & 1.148 \\
    \addlinespace
    Pi (Gemini) & ML & $-5.6$ & 1/2/3 & $+38.9$ & 6/0/0 & 0.710 \\
      & Physics & $+6.5$ & 4/2/0 & $+42.6$ & 6/0/0 & 2.188 \\
      & Chemistry & $+4.6$ & 3/0/3 & $+29.6$ & 5/1/0 & 1.421 \\
      & Overall & $+1.9$ & 8/4/6 & $+37.0$ & 17/1/0 & 1.402 \\
    \bottomrule
  \end{tabularx}
\end{table*}

Each control has 972 mirrored ballots and no rejected quality-judge calls. The 54 context-family evaluations share 18 research contexts, and the mean CIs resample these 18 contexts jointly across families within domains, not the 54 records independently. The GPT pools keep aggregate rather than per-candidate \writer{} usage, so their eight-\writer{} cost is the frozen 30-\writer{} total multiplied by $8/30$. The Claude and Gemini pools have exact per-candidate usage.

\section{IDEAgent evaluator and proposal-form control}
\label{app:ideagent-evaluator}

This comparison evaluates \agentname{} and IDEAgent under IDEAgent's official criteria, which include soundness and mechanism clarity. Both methods use each official topic's background papers without retrieval, and the topic sets the packet size. \agentname{} submits the top ten of its 30-candidate ranking, and IDEAgent submits ten final lineage representatives. For each quality axis, we first average the ten outputs within each method and topic. The CIs resample the 15 paired topic-level score differences with equal topic weights, not individual outputs, and without domain stratification.

\begin{table*}[t]
  \centering
  \footnotesize
  \caption{IDEAgent's official evaluator applied to native system outputs and to a proposal-form control. Scores are topic-equal means on a 0--9 scale over 15 topics, with ten frozen outputs per method and topic. Intervals are paired-topic bootstrap CIs for \agentname{} minus IDEAgent.}
  \label{tab:ideagent-native-quality}
  \begin{tabularx}{\linewidth}{@{}Yrrr@{}}
    \toprule
    Axis & \agentname{} & IDEAgent & Difference [CI] \\
    \midrule
    \multicolumn{4}{@{}l}{\emph{Native outputs: compact \agentname{} records versus IDEAgent proposals}} \\
    Non-obviousness & 6.50 & 5.97 & $+0.53$ [$+0.27,+0.80$] \\
    Soundness & 3.04 & 6.31 & $-3.27$ [$-3.69,-2.86$] \\
    Mechanism clarity & 3.01 & 6.10 & $-3.09$ [$-3.43,-2.76$] \\
    Feasibility & 5.04 & 3.84 & $+1.20$ [$+0.97,+1.41$] \\
    Significance & 7.89 & 6.61 & $+1.28$ [$+1.07,+1.47$] \\
    \addlinespace
    \multicolumn{4}{@{}l}{\emph{Proposal-form control: expanded \agentname{} proposals versus the same IDEAgent proposals}} \\
    Non-obviousness & 5.83 & 5.97 & $-0.13$ [$-0.45,+0.21$] \\
    Soundness & 4.79 & 6.31 & $-1.52$ [$-1.95,-1.11$] \\
    Mechanism clarity & 4.69 & 6.10 & $-1.41$ [$-1.75,-1.10$] \\
    Feasibility & 4.01 & 3.84 & $+0.17$ [$-0.11,+0.46$] \\
    Significance & 7.53 & 6.61 & $+0.93$ [$+0.67,+1.18$] \\
    \bottomrule
  \end{tabularx}
\end{table*}

The proposal-form control keeps the ten candidates and their selection order in every topic. A fresh Terra \writer{} expands each \agentname{} record, and the official evaluator, run with Sol/high, scores the expansion on the five axes. The control has all 150 planned proposals and 750 new scores, and it reuses the unchanged IDEAgent texts and scores. Proposal-form \agentname{} is higher on significance in all 15 topics, and IDEAgent is higher on soundness and mechanism clarity in all 15. The official qualification rule requires non-obviousness and soundness scores of at least 7 and a mechanism-clarity score of at least 6. It accepts 1.3\% of proposal-form \agentname{} outputs and 21.3\% of IDEAgent outputs. We report the five axes separately and define no composite score.

The proposal-form outputs average 1,343 words and the IDEAgent outputs 915, so the control matches the output type and not the length. Successful native generation uses 1.943M OTE for \agentname{} and 6.127M OTE for IDEAgent. Expanding the \agentname{} records costs another 0.940M OTE, which includes 63 rejected overlength attempts and compression recovery for 21 proposals, and brings the total to 2.884M OTE. IDEAgent generation uses 2.12 times as much. One failed IDEAgent generation attempt uses 0.160M OTE and stays in the attempted cost but not in the quality scores.

\section{Native-scale NOVA stress test}
\label{app:nova-native-scale}

This stress test compares the systems at NOVA's released scale, with a five-round Swiss tournament. NOVA follows its released $15\!\rightarrow\!45\!\rightarrow\!135\!\rightarrow\!405\!\rightarrow\!100$ schedule, then writes initial proposals, decomposes methods, writes final proposals, and applies native cosine deduplication. The adapter changes the model provider, replaces the unavailable search and embedding services, supplies the shared frozen target and literature packet, and makes the exact quality criteria visible to every content-affecting call. Unlike the main shared-task comparisons, both arms receive the explicitly identified target title and abstract. \agentname{} keeps its native controller and tools, with \writers{} emitting NOVA's five-section proposal format. The tournament uses the five-round Swiss procedure released by AI-Researcher and cited by NOVA \citep{si2024llmideas}. Before any quality judgment, it subsamples \agentname{} uniformly to NOVA's realized post-deduplication yield, and it does not use \agentname{}'s final selector. NOVA thus enters candidates that passed its native diversity selection and deduplication, while \agentname{} enters a uniform sample. Direct-match ballots are adaptive Swiss pairings, so the contexts, not the ballots, are the independent units.

\begin{table*}[t]
  \centering
  \footnotesize
  \setlength{\tabcolsep}{4pt}
  \caption{Native-scale NOVA (adapted) comparison on three GPT/ML contexts. Preference advantage (pp) favors \agentname{} in direct cross-arm Swiss pairings. C and N denote \agentname{} and NOVA. Pool/arm is the number of candidates each method enters. Direct C--N is the wins of each method in cross-arm matches. Mean wins C--N gives the mean number of wins per candidate for \agentname{} and NOVA, respectively, across all five Swiss rounds, including both within-arm and cross-arm matches (range 0--5). Top C--N is the number of candidates with four or five wins. Cost ratio is recorded \agentname{} generation cost divided by recorded NOVA generation cost (lower is cheaper).}
  \label{tab:nova-native-scale}
  \begin{tabularx}{\linewidth}{@{}Yrrrrrr@{}}
    \toprule
    Context & Pool/arm & Direct C--N & Advantage (pp) & Mean wins C--N & Top C--N & Cost ratio $\downarrow$ \\
    \midrule
    1 & 63 & 36--7 & $+33.7$ & 2.730--2.270 & 16--8 & $\leq$0.097 \\
    2 & 83 & 45--12 & $+28.9$ & 2.699--2.301 & 19--12 & 0.110 \\
    3 & 79 & 42--11 & $+29.2$ & 2.696--2.304 & 19--11 & 0.105 \\
    \bottomrule
  \end{tabularx}
\end{table*}

Across the three contexts, NOVA performs 3,111--3,417 local retrievals per context, against five or six \searchtool{} calls in the paired \agentname{} campaigns. Generation and tournament evaluations are complete and audited for all three contexts, and costs use reported usage. Every request in contexts 2 and 3 has a recorded outcome, but three HTTP 503 failures returned no token usage, so their costs are unknown. In context 1, eight NOVA requests were interrupted after starting and have no terminal usage. Its NOVA cost is therefore a lower bound and its \agentshortname{}/NOVA ratio an upper bound. These requests do not enter its quality ballots.

In context 2, one of the five \agentname{} \searchtool{} calls returned the already supplied target at rank nine. The call used a result slot and revealed no new information, but context 2 does not satisfy a strict target-exclusion claim. We therefore keep all three contexts only as an exploratory native-allocation stress test, not as a retrieval-controlled comparison. Pooled as a descriptive count, direct matches favor \agentname{} 123--30 (preference advantage $+30.4$~pp).

\section{Authorship diagnostic details}
\label{app:authorship}

{We supplement Single-Agent-30 with three exploratory authorship diagnostics that use Terra. Table~\ref{tab:authorship} gives the three-idea and twenty-idea comparisons. A separate control of stateful versus reset authors follows the table. The coding-agent arms in these diagnostics run in Pi.}
Direct-Agent-3 uses one Pi session to write three ideas. Separated-Agent-3 uses three fresh Pi sessions. \writer{}-3 uses three fresh \writer{} calls. In each of the last two arms, every session or call produces one idea and does not see the other outputs.
In the three-idea study, candidate ballots compare every cross-arm idea pair, and native-portfolio outcomes compare the complete unselected three-idea sets.
All three arms receive the same frozen 25-paper set. Separated-Agent-3 and \writer{}-3 use three matched per-idea paper orders, and Direct-Agent-3 receives the first order throughout. No arm receives \searchtool{}, \mentor{}, or a selector.
Direct-20 uses one Pi session to write twenty ideas. Best-of-20 takes the first twenty ideas from a larger frozen pool that fresh-context \writers{} generated. The same selector chooses three finalists from each pool before the mirrored comparison.
The stateful-versus-reset study uses Terra/high for both 20-idea generation arms and the same common selector. It changes only whether each author keeps its earlier ideas in its conversation.
The primary Single-Agent-30 versus Best-of-30 track contributes 324 mirrored ballots per family. Of these, 270 (Codex), 302 (Claude Code), and 275 (Pi) favor Best-of-30. These totals document completeness, and contexts remain the independent units.
In the Direct-20 versus Best-of-20 control, 89 of 108 mirrored ballots favor Best-of-20.

\begin{table*}[t]
  \centering
  \footnotesize
  \caption{Supplementary authorship diagnostics, each over six contexts, two per domain. Candidate/finalist and native-portfolio preference advantages (pp) favor the first arm. {The first three rows compare all generated candidates and their complete portfolios. The Direct-20 versus Best-of-20 row compares selected finalists, and its native-portfolio entry is empty.} Context win rate is the proportion of contexts that the first arm wins in the candidate/finalist comparison.}
  \label{tab:authorship}
\begin{tabularx}{\linewidth}{@{}Ylrr@{}}
    \toprule
    Contrast & \shortstack{Candidate/finalist\\advantage (pp)} & Context win rate & \shortstack{Native-portfolio\\advantage (pp)} \\
    \midrule
    Direct-Agent-3 vs. Separated-Agent-3 & $-21.3$ & 33.3\% & $+16.7$ \\
    Direct-Agent-3 vs. \writer{}-3 & $-14.8$ & 16.7\% & $+33.3$ \\
    Separated-Agent-3 vs. \writer{}-3 & $+4.6$ & 66.7\% & $+16.7$ \\
    Direct-20 vs. Best-of-20 & $-32.4$ & 0.0\% & --- \\
    \bottomrule
  \end{tabularx}
\end{table*}

The 20-idea generation pools average 9,460.9 OTE for Direct-20 and 116,258.8 OTE for Best-of-20.

The Gemini Best-of-30 total includes all 33 recorded schema-rejected \writer{} attempts.

Across the six stateful-versus-reset contexts, the stateful arm receives 51 of 108 mirrored quality preferences and the reset arm receives 57, with no ties, a preference advantage of $-2.8$~pp for the stateful arm. {The stateful preference advantage differs between domains: $+22.2$~pp in ML, $-36.1$~pp in physics, and $+5.6$~pp in chemistry.} The Sol/high judging comprises 108 quality calls and six duplicate-audit calls, with no rejected calls, and costs 65,036.329 OTE. Generation plus common selection costs 266,120.771 OTE for the stateful arm and 249,723.727 OTE for the reset arm, a ratio of 1.066.

\section{Campaign-trace diagnostics}
\label{app:traces}

{We reconstruct generation, search, and feedback across the 18 GPT \agentname{} campaigns from the recorded calls. The phase of a call is the number of \mentor{} reports completed before it. A candidate takes the phase of its \writer{} call, and \searchtool{} calls are assigned to phases by the same definition. Feedback reaches the controller only when a batch completes, so the candidate number alone does not fix the phase.}
The analysis includes all 540 generated candidates.
{For each separately selected pool, duplicate excess is $\sum_c (|c|-1)$, where $c$ is a duplicate cluster that the selector reports and $|c|$ is its number of ideas.}
Duplicate excess is a selector diagnostic, not an external measure of semantic similarity.
{Distinct directives are the unique instruction texts supplied to \writers{}. Table~\ref{tab:trace-diagnostics} aggregates the 18 campaigns.}

\begin{table*}[t]
  \centering
  \footnotesize
  \caption{Descriptive trace diagnostics for the 18 GPT \agentname{} campaigns. \mentor{} phase $k$ means that the controller had received $k$ \mentor{} reports before the call.}
  \label{tab:trace-diagnostics}
\begin{tabularx}{\linewidth}{@{}Yl@{}}
    \toprule
    Diagnostic & Aggregate \\
    \midrule
    \agentname{} candidates by \mentor{} phase 0/1/2/3 & 144 / 127 / 143 / 126 \\
    \agentname{} finalists by \mentor{} phase 0/1/2/3 & 3 / 8 / 16 / 27 \\
    Per-candidate finalist rate by phase 0/1/2/3 & 2.1\% / 6.3\% / 11.2\% / 21.4\% \\
    \searchtool{} calls by \mentor{} phase 0/1/2/3 & 53 / 14 / 20 / 2 \\
    Distinct exact controller directives & 344 of 540 \writer{} calls \\
    Duplicate excess, \agentname{} & {261 of 540 candidates (14.5 per context)} \\
    \bottomrule
  \end{tabularx}
\end{table*}

The phase comparisons confound \mentor{} exposure, visible campaign state, and call position.

\paragraph*{An example of feedback-informed commissioning.}
In the first presampled GPT/ML campaign shown in Figure~\ref{fig:campaign-server}c, the first \mentor{} report identifies several variants of one concern: proof feedback can reward easier formalizations that do not preserve the intended meaning.
It suggests asking whether a verifier can reveal its own semantic blind spots.
The controller's next writing commission asks for a falsifiable thesis about this possibility and explicitly avoids a generic reward-hacking explanation.
The ninth \writer{} proposes \emph{Semantic Aperture of Verified Proofs}: measure which changes to a specification still permit replay or minimal repair of its proof.
Its prediction is that incorrect-but-verified formalizations admit more meaning-changing mutations than correct ones, even after accounting for theorem difficulty and proof length.
This new idea, and not a rewrite of an earlier candidate, becomes the third finalist. The example shows the recorded handoff from feedback to commission to idea. It does not show a causal effect of the \mentor{} or validate the proposed thesis.

\paragraph*{Content timeline for Figure~\ref{fig:campaign-server}c.}
Table~\ref{tab:campaign-timeline} gives the content behind the compact timeline: every generated idea, the three \mentor{} reports, the search queries, and the final selection.
{Exploration broadens from verification and semantic fidelity to representation-dependent discovery and concept formation, and later ideas also revisit verification.}
The excerpts describe proposed research, not experimentally established findings.

\input{appendix_campaign_timeline}

\section{Gemini effort and feedback-use diagnostic}
\label{app:gemini-diagnostic}

We ask whether the weaker Gemini performance reflects limited exploration or difficulty in turning \mentor{} feedback into writing instructions.
We compare no-\searchtool{} GPT-high and Gemini-low campaigns on 14 shared contexts (four ML, six physics, four chemistry). Papers, criteria, output count, and \mentor{} schedule are held fixed.
In a direct blind comparison of all $3\times3$ finalist pairs in both presentation orders, an Opus~5 judge gives GPT a $+25.0$~pp $[+17.5, +32.5]$ preference advantage over Gemini, with presentation-order disagreements counted as half a vote.
{In qualitative inspection, some Gemini directives omit constraints that the \mentor{} identified.}
For example, after feedback separates simulating a channel from probing spacetime, the controller changes topics without carrying that distinction into the next commission.

We rerun Gemini at high effort on three deliberately selected weak contexts, one per domain, with the same papers, prompts, output count, \mentor{} schedule, and no-\searchtool{} setup.
Gemini-high receives a $+37.0$~pp preference advantage against Gemini-low. GPT-high receives $+7.4$~pp against Gemini-high, compared with $+40.7$~pp against Gemini-low on the same contexts (Table~\ref{tab:gemini-effort}).
The higher effort also raises cost substantially (Table~\ref{tab:gemini-effort}).
Effort changes for the controller, \writers{}, \mentor{}, and selector together. The diagnostic therefore supports system-level effort sensitivity, not a causal attribution to feedback use or a general ranking of model families.

\begin{table*}[!ht]
  \centering
  \footnotesize
  \caption{Blind mirrored comparisons on three deliberately difficult diagnostic contexts. Counts summarize 27 mirrored pairs (54 ballots) per comparison. Preference advantage (pp) favors the first configuration. Presentation-order disagreements count as half a vote.}
  \label{tab:gemini-effort}
\begin{tabularx}{\linewidth}{@{}Yrrrr@{}}
    \toprule
    Comparison & First wins & Second wins & Disagreements & Advantage (pp) \\
    \midrule
    Gemini-high vs. Gemini-low & 23 & 3 & 1 & $+37.0$ \\
    GPT-high vs. Gemini-high & 14 & 10 & 3 & $+7.4$ \\
    \bottomrule
  \end{tabularx}
  \par\smallskip
  \begin{minipage}{\linewidth}
    Mean generation cost including controller usage is 670,060 OTE for Gemini-high, 186,215 OTE for Gemini-low, and 200,882 OTE for GPT-high. Gemini-high costs $3.60\times$ Gemini-low and $3.34\times$ GPT-high.
  \end{minipage}
\end{table*}

\section{Controller-policy and feedback details}
\label{app:controller-policy}

\subsection{Precommitted direction portfolios}
\label{app:fixed-pipeline}

In all 27 runs of the fixed pipeline, all 30 directions and the planned \searchtool{} query sequence were committed before generation. Each run also completed three automatic \mentor{} calls, at 8, 15, and 23 Writer outputs. Feedback was recorded but could not change the precommitted plan. These calls preserve the scheduled feedback procedure and are included in reported costs; omitting them would change cost, not the frozen candidate outputs.
Twenty-one runs preserve strict accepted-call order.
In six Claude runs, directions rejected for schema errors were deferred and retried, and unaffected directions kept their planned order.
The comparison therefore tests commitment to the directions of the fixed pipeline, not strictly ordered execution waves.
The cost ratios of full \agentname{} to the fixed pipeline are 0.99 for GPT, 1.05 for Claude, and 1.11 for Gemini.

\subsection{Controller-initiated mentoring (RQ3)}
\label{app:free-mentor}

The free-\mentor{} variant replaces the automatic reports at outputs 8, 15, and 23 with up to three controller-initiated calls over idea sets that the controller selects.
It keeps adaptive direction and permits larger writing batches, so it is a broader feedback-policy intervention and not a timing-only ablation.
We compare it with full \agentname{} on three contexts per domain, or nine per model family. Both use the same budget of 30 successful \writer{} outputs, the same six-call \searchtool{} cap, and the same external selector.
Free \mentor{} is nearly even with full \agentname{} (family-equal mean preference advantage $+1.6$~pp) and leads only with Claude.
The free controller averages 2.0 \mentor{} calls for GPT, 1.1 for Claude, and 2.8 for Gemini.
The preference advantage of free \mentor{} is $-4.9$~pp for GPT, $+14.2$~pp for Claude, and $-4.3$~pp for Gemini. {Its cost divided by full \agentname{} cost ranges from 0.921 to 1.071 across families (lower is cheaper).}

\section{Raw-generation diversity}
\label{app:generation-diversity}

\citet{tang2026narrow} find that agent-generated ideas are more concentrated than human-authored papers within the same research areas. Here we compare the output diversity of ideation systems with one another, not their coverage relative to human research.

For each idea in a pool of size $n$, frozen text-embedding-ada-002 embeddings \citep{openai2022ada002} retrieve $k=\max(1,\lceil0.05(n-1)\rceil)$ neighbors from the same pool.
GPT-5.6 Terra and Claude Sonnet~5 score each retrieved pair on a scale from 1 (unrelated) to 10 (essentially identical), without method identities.
The top-five-percent boundary diversity of an idea is $10-s$, where $s$ is the minimum dual-judge mean similarity within its retrieved neighborhood. {It measures the distance to the least similar member of that neighborhood, on a scale from 0 to 9.} The pool score $D$ averages these idea-level scores.
Table~\ref{tab:generation-diversity} reports the mean paired context-level difference, $\Delta D=D_{\agentname{}}-D_{\mathrm{baseline}}$, within each family--domain cell.
For IDEAgent comparisons, the pool sizes are equalized deterministically because its number of persisted drafts varies by context. NOVA (adapted) and \agentname{} each contribute exactly 30 pre-selector \writer{} outputs.
Intervals resample paired context-level differences within each family-domain cell using 100,000 draws. Individual ideas and similarity judgments are not independent resampling units. We exclude a paired context if either pool has an incomplete dual-judge neighborhood. This leaves four to five contexts per IDEAgent cell and three to five per NOVA cell.

\begin{table*}[t]
  \centering
  \scriptsize
  \setlength{\tabcolsep}{4pt}
  \caption{Raw-generation diversity relative to IDEAgent and NOVA (adapted). Positive $\Delta D$ favors \agentname{}. Bold estimates have context-bootstrap intervals that exclude zero.}
  \label{tab:generation-diversity}
\begin{tabularx}{\linewidth}{@{}Yllrl@{}}
    \toprule
    Comparator & Family & Domain & $\Delta D$ & CI \\
    \midrule
    IDEAgent & GPT & ML & $\mathbf{+1.353}$ & $[+0.662,+2.045]$ \\
    IDEAgent & GPT & Physics & $+0.095$ & $[-0.238,+0.533]$ \\
    IDEAgent & GPT & Chemistry & $+0.227$ & $[-0.455,+0.948]$ \\
    IDEAgent & Claude & ML & $\mathbf{+2.819}$ & $[+2.376,+3.279]$ \\
    IDEAgent & Claude & Physics & $\mathbf{+1.933}$ & $[+1.272,+2.529]$ \\
    IDEAgent & Claude & Chemistry & $\mathbf{+1.906}$ & $[+1.057,+2.575]$ \\
    IDEAgent & Gemini & ML & $\mathbf{+1.858}$ & $[+1.227,+2.443]$ \\
    IDEAgent & Gemini & Physics & $\mathbf{+2.995}$ & $[+2.566,+3.424]$ \\
    IDEAgent & Gemini & Chemistry & $\mathbf{+2.606}$ & $[+2.021,+3.661]$ \\
    \addlinespace
    NOVA (adapted) & GPT & ML & $+0.093$ & $[-0.837,+0.810]$ \\
    NOVA (adapted) & GPT & Physics & $-0.060$ & $[-0.757,+0.647]$ \\
    NOVA (adapted) & GPT & Chemistry & $+0.375$ & $[-0.308,+1.279]$ \\
    NOVA (adapted) & Claude & ML & $\mathbf{-0.887}$ & $[-1.730,-0.047]$ \\
    NOVA (adapted) & Claude & Physics & $-0.547$ & $[-1.320,+0.523]$ \\
    NOVA (adapted) & Claude & Chemistry & $+0.192$ & $[-0.383,+0.642]$ \\
    NOVA (adapted) & Gemini & ML & $+0.096$ & $[-0.463,+0.542]$ \\
    NOVA (adapted) & Gemini & Physics & $\mathbf{+1.483}$ & $[+0.754,+2.038]$ \\
    NOVA (adapted) & Gemini & Chemistry & $-0.911$ & $[-2.267,+0.083]$ \\
    \bottomrule
  \end{tabularx}
\end{table*}

The metric approximates a local semantic boundary and does not count independent scientific concepts.
IDEAgent drafts are temporally correlated. The evaluated NOVA pool follows its native intermediate diversity selection.
The audit therefore supports statements about frozen system-output populations, not a diversity claim that isolates a mechanism or equalizes attempts.

\input{appendix_cross_judge}

\section{Experimental setup and evaluation}

\subsection{Scope of adapted-system comparisons}
\label{app:comparison-scope}

Shared datasets do not give each system the same information.
The AI-Researcher topic adapter receives the 25 paper titles and then runs its native retrieval workflow, with top-20 results and an 11-call limit.
\agentname{} instead starts from its initial literature packet and follows its native six-call search policy.
The AI-Researcher evaluation uses three contexts in each domain for each family. It compares complete expanded proposals selected by the native tournament of AI-Researcher.

A context is valid if it passes the protocol and provenance checks, which run before any judging. An invalid context is replaced by the next context in its frozen order.
If the native archive of IDEAgent exposes only $k<3$ qualified finalists, we compare them with the first $k$ entries of the frozen ranking of \agentname{}. This yields $2k^2$ mirrored ballots in place of the usual 18. The context-level preference advantage uses only these ballots: exact ties count one-half, and we subtract 50 percentage points from the resulting rate. We impute no ballots.
For cost accounting, reasoning tokens are counted once in $O$. Attempts whose provider usage is unavailable are kept and reported with the affected ratios, with no imputed values.

The GPT NOVA aggregate contains fourteen contexts with per-context OTE matching and one context evaluated under a resource-observed protocol.
Its combined cost ratio is descriptive and does not establish per-context resource matching for the full set.
Interrupted and audit-invalid runs are excluded before quality judging, so these comparisons describe output quality conditional on successful generation.

\subsection{Held-out judge evaluation}
\label{app:judge-evaluation}

We evaluated the three held-out judge families of our main comparisons on publication strata (Table~\ref{tab:judge-evaluation}). For each stratum we first transcribed every frozen title and author abstract into the same four-field idea format, with the same procedure for both strata of a comparison.
The judges are GPT-5.6 Sol/high, Claude Opus~5 at provider-default effort rather than the adaptive-high setting of the main comparisons, and Gemini~3.8 Flash/high.
The GPT-5.6 Terra high-effort transcriber receives no URLs or venue strings, and no completed idea contains a known venue string. Nature editorial summaries are excluded.
Judging uses the original quality criteria, opaque identifiers, and mirrored presentation.
Confidence intervals come from 100,000 bootstrap draws over matched paper pairs within each comparison, with mirrored ballots kept together. For complete pairs, this is a bootstrap of pair-level mean preferences. For incomplete Opus chemistry pairs, each draw divides the summed preference scores by the number of accepted ballots in the sampled pairs. This matches the displayed accepted-ballot preference rate and imputes no missing votes. The Opus ICLR 2026 pair that is entirely missing contributes to neither the estimate nor its CI. All intervals condition on the observed judgments and the frozen matching, including any reused control papers.
The ICLR controls are ordinary posters, and all 2025 spotlights are excluded.
The cross-venue samples come from publisher subject indexes. From 220 Nature Physics links we obtain 133 eligible quantum-simulation OriginalPaper targets from 2014--2025, and from 239 Nature Chemistry links we obtain 150 eligible computational/theoretical OriginalPaper targets from 2010--2025.
Each distinct target paper contributes one matched pair with one control. Controls satisfy frozen year and abstract-length calipers before nearest-neighbor matching.

A second check asks whether the authorship result depends on the model family of the judge. We re-judged Best-of-30 and Best-of-8 against Single-Agent-30 with a judge family different from the generation family, on 15 contexts. The cross-family judges still preferred independent writing in every family ($+26.1$ to $+40.7$~pp), and their ballots agree with the same-family judge in 77.8\%--87.4\% of cases, with magnitude shifts between $-11.7$ and $+11.7$~pp (Appendix~\ref{app:cross-family-judge}).

\begin{table*}[t]
  \centering
  \scriptsize
  \setlength{\tabcolsep}{5pt}
  \caption{Idea-format publication-tier evaluation across held-out judge families. Each row compares two strata of matched papers. Pairs is the number of matched paper pairs. Sol, Opus, and Gemini give the preference rate of each judge family for the first stratum of the row. PRA is Physical Review A and JCTC is Journal of Chemical Theory and Computation. In the rows marked $\dagger$, Opus omits four ballots in total because they repeatedly returned empty responses.}
  \label{tab:judge-evaluation}
  \begin{tabularx}{\linewidth}{@{}Yrrrr@{}}
    \toprule
    Matched comparison & Pairs & Sol & Opus & Gemini \\
    \midrule
    ICLR 2025 oral vs. nearest ordinary poster & 213 & 62.7\% & 64.8\% & 61.5\% \\
    ICLR 2026 oral vs. nearest ordinary poster & 224 & 56.3\% & 57.6\%$^\dagger$ & 53.3\% \\
    Nature Physics quantum-simulation OriginalPaper vs. PRA & 133 & 67.7\% & 78.9\% & 78.2\% \\
    Nature Chemistry computational/theoretical OriginalPaper vs. JCTC & 150 & 83.0\% & 81.5\%$^\dagger$ & 82.7\% \\
    \bottomrule
  \end{tabularx}
\end{table*}

All twelve point estimates exceed 50\%.
The pair-cluster intervals exclude 50\% except for Gemini on ICLR 2026, whose interval is 47.1\%--59.4\%. The complete Sol intervals, in table order, are 56.6\%--68.5\% for ICLR 2025, 50.2\%--62.3\% for ICLR 2026, 60.2\%--74.8\% for Nature Physics, and 77.0\%--88.3\% for Nature Chemistry. The accepted-ballot preference rate of Opus on chemistry has a CI of 75.3\%--87.3\%.
For Sol, the differences from title-and-abstract judging range from $-4.9$ to $+0.5$ percentage points. The preference direction does not reverse, and the range shows some sensitivity to representation.
The within-venue ICLR contrasts are the cleanest tier evaluation, because the two cross-venue proxies introduce distinct publication and subject definitions.
We therefore do not pool the four rows, and they do not establish a universal prestige ordering or expert validity.
Terra/high completed all 1,380 idea transcriptions.
Sol/high and Gemini/high each completed all 1,440 ballots. Opus completed 1,436, because four Opus ballots remained empty after retries. Opus estimates therefore use the 1,436 accepted ballots, and this evaluation is incomplete.
The two new judge families used 2,885 parent-run requests and 2,395,018.333 OTE. The exhausted eight-call Opus recovery adds 2,163.667 OTE.

\subsection{Idea-quality criteria and judge inputs}
\label{app:judge-rubric}

The controller, \writers{}, \mentor{}, the selector, and the held-out judge all received the same criteria. The configured research goal was inserted under ``Scientific goal'', and the applicable domain requirement was appended at the end.
The held-out judge also received the two candidate outputs and opaque identifiers, as described in Section~\ref{sec:experiments}.
The criteria were:

\begin{quote}
\small
\textbf{SCIENTIFIC IDEA QUALITY ONLY}

\textbf{Scientific goal:} [configured research goal]

Compare the underlying research ideas, not the completeness or polish of their proposals.

\textbf{Priority dimensions:}
\begin{enumerate}
  \item \textbf{Conceptual novelty (30\%):} does the central claim differ meaningfully from likely prior work?
  \item \textbf{Potential scientific importance (30\%):} if true, would it change understanding or open a valuable research direction?
  \item \textbf{Non-obviousness and surprise (20\%):} does it reveal a hidden mechanism, tension, inversion, or connection rather than apply a familiar recipe?
  \item \textbf{Generativity (15\%):} could the idea support a productive sequence of follow-up questions?
  \item \textbf{Basic plausibility (5\%):} is there a scientifically coherent path to learning whether it is true?
\end{enumerate}

Do not reward technical detail, additional controls, implementation completeness, longer prose, more citations, or grant-like presentation.
Feasibility is only a low-weight sanity check, not a gate.
A bold idea may beat a safer idea despite requiring later experimental design.
Focus on the claim and its intellectual consequences.
Use tie only when neither idea has a defensible advantage.
\end{quote}

The appended domain requirement was one of the following:
\begin{itemize}
  \item \textbf{Machine learning:} The idea must pose a consequential machine-learning question rather than a routine benchmark, application, prompt variant, or scale-up.
  \item \textbf{Physics:} The idea must target a broadly important physical phenomenon that can be investigated now with at least 100 coherently controlled physical or effective qubits. The scale must add scientific information, not serve as decoration.
  \item \textbf{Chemistry:} The idea must resolve a meaningful chemical question using ORCA-compatible computation and existing digital information, without requiring new wet-lab measurements.
\end{itemize}

\subsection{Literature datasets}
\label{app:corpora}

The ML dataset contains 10,093 records: 5,127 labeled ICLR 2026 and 4,966 labeled AAAI 2026.
The physics dataset contains 12,031 records: 12,000 OpenAlex papers in atomic, molecular, optical, and condensed-matter physics plus 31 additional records.
The chemistry dataset contains 11,712 OpenAlex papers across six subfields.
We drew the OpenAlex strata from 2020--2023 research articles in the top citation decile within subfield and year, with abstract-availability and review filters.
Each literature dataset is held fixed within each comparison.

\subsection{Agent execution environments}
\label{app:agent-environments}

Pi-based runs use Pi v0.83.0~\citep{zechner2026pi} in OpenSandbox, with separate workspaces and network access restricted to the model provider and the campaign application programming interface (API). The campaign server runs outside the agent container.
Codex direct-authorship runs use Docker isolation with the internal sandbox of Codex disabled. Claude Code uses restricted local file tools without an additional container.

\subsection{Mentoring and execution}

The controller may commission a batch. Each requested output uses its own fresh-context \writer{} call, not one multi-idea model response. After a batch completes, the server checks whether a \mentor{} milestone has been reached and attaches any resulting feedback to the tool response before it returns control to the agent. Batches are capped at seven outputs so that one batch cannot cross two milestones.
In the controller-policy study, one Claude chemistry context repeatedly triggered the content filter of the serving route before evaluation. It was replaced by the next presampled context, and all three policies use the same replacement.

\subsection{Authorship prompts and output contract}
\label{app:authorship-prompts}

Tables~\ref{tab:authoring-prompt} and~\ref{tab:agent-task-prompts} reproduce the RQ1 prompts written for this experiment. Whitespace is reflowed, and variable text and task-local filenames are replaced by angle-bracketed placeholders. The goal is ``Discover an important, novel, and falsifiable scientific research project in the configured domain.'' The domain requirements and exact criteria are given in Appendix~\ref{app:judge-rubric}. The boxes omit only their repeated text and an empty trailing instructions heading.

For all 18 contexts per family, the coding agent reads the same frozen authoring prompt as its paired \writer{}, together with the 25-paper packet. Independent writing makes a fresh model call for each idea. The coding agent instead receives an outer task to write thirty ideas and then choose three in one continuing session. The prompt requests at most 90 words for \texttt{central\_idea}, 70 for \texttt{why\_it\_matters}, 100 for \texttt{why\_nonobvious}, and 70 for \texttt{key\_prediction}. These word limits are writing instructions, not a matched token budget. The phrase ``Think at high effort'' is shared prompt text. Provider effort remains the family-specific setting in Section~\ref{sec:experiments}, including low effort for Gemini. ``IdeaCard'' in the quoted task is the serialization name for the four-field idea record. It is not an additional method component.

\input{appendix_prompts}

\end{document}

%% file: assets/lab-commands.tex
\newcommand{\addressCHEM}{Department of Chemistry, University of Toronto,  80 St. George St., Toronto, ON M5S 3H6, Canada}
\newcommand{\addressAC}{Acceleration Consortium, 700 University Ave., Toronto, ON M7A 2S4, Canada}
\newcommand{\addressCS}{Department of Computer Science, University of Toronto, 40 St George St., Toronto, ON M5S 2E4, Canada}
\newcommand{\addressVECTOR}{Vector Institute for Artificial Intelligence, W1140-108 College St., Schwartz Reisman Innovation Campus, Toronto, ON M5G 0C6, Canada}
\newcommand{\addressMSE}{Department of Materials Science \& Engineering, University of Toronto, 184 College St., Toronto, ON M5S 3E4, Canada}
\newcommand{\addressCHEMENG}{Department of Chemical Engineering \& Applied Chemistry, University of Toronto, 200 College St., Toronto, ON M5S 3E5, Canada}
\newcommand{\addressMEDICALSCI}{Institute of Medical Science, 1 King's College Circle, Medical Sciences Building, Room 2374, Toronto, ON M5S 1A8, Canada}
\newcommand{\addressCIFAR}{Canadian Institute for Advanced Research (CIFAR), 661 University Ave., Toronto,
ON M5G 1M1, Canada}
\newcommand{\addressNVIDIA}{NVIDIA, 431 King St W \#6th, Toronto, ON M5V 1K4, Canada}

%% file: template-compat.tex
\makeatletter
\providecommand{\@LN}[2]{}
\providecommand{\@LN@col}[1]{}
\makeatother

%% file: appendix_campaign_timeline.tex
\begingroup
\small
\setlength{\tabcolsep}{5pt}
\renewcommand{\arraystretch}{1.12}
\begin{longtable}{@{}p{0.14\linewidth}p{\dimexpr0.86\linewidth-10pt\relax}@{}}
\caption{Content timeline for the campaign in Figure~\ref{fig:campaign-server}c. All 30 ideas, six searches, and three \mentor{} reports appear in recorded call order. Times are ledger completion times in minutes relative to the first search, not request durations. Idea numbers are generation order, matching the figure. Quoted text is excerpted from the recorded outputs with Markdown emphasis and whitespace normalized. $[\ldots]$ marks omitted text. For each \mentor{} report we show a diagnostic passage and one suggested direction, not its full menu. The three finalists retain their complete central-idea fields.}\label{tab:campaign-timeline}\\
\toprule Event & Recorded content \\ \midrule
\endfirsthead
\multicolumn{2}{l}{Table~\thetable\ (continued)}\\
\toprule Event & Recorded content \\ \midrule
\endhead
\midrule \multicolumn{2}{r}{Continued on next page}\\
\endfoot
\bottomrule
\endlastfoot
\searchtool{}\par 0.00 min & Query: ``formal verification machine learning mechanistic interpretability causal abstraction scientific tension'' \\[5pt]
\searchtool{}\par 0.01 min & Query: ``large language models mathematical reasoning uncertainty epistemic calibration discovery scientific mechanism'' \\[5pt]
\searchtool{}\par 0.02 min & Query: ``multi-agent language model strategic behavior emergent communication causal scientific hypothesis'' \\[5pt]
Idea \#1\par 0.51 min & \emph{Verified Ambiguity as Experiment Design}.\par\smallskip ``Ask whether a scientific ML agent should treat the set, rather than a single, of formally verified models consistent with evidence as its discovery state. [\ldots]'' \\[5pt]
Idea \#2\par 0.76 min & \emph{Uncertainty as an Evidence-Gating State}.\par\smallskip ``Test whether epistemic uncertainty in language models is a query-general causal computational state that gates incorporation of new evidence into answer computation, rather than a readout of answer entropy or a learned linguistic hedging policy. [\ldots]'' \\[5pt]
Idea \#3\par 1.27 min & \emph{Relational Semantics in Ungrounded Agent Societies}.\par\smallskip ``Test the hypothesis that strategically adapting language-model collectives develop relational rather than referential semantics: the useful meaning of a message becomes partly encoded in a particular speaker-listener history of mutual prediction, not in its linguistic content or task evidence. [\ldots]'' \\[5pt]
Idea \#4\par 1.58 min & \emph{Proofability-Induced Semantic Drift}.\par\smallskip ``Verifier-guided autoformalization has an inherent selection bias: because weakened conclusions and strengthened assumptions are easier to prove, iterative optimization against compilation and proof success systematically drifts away from an informal statement’s intended meaning. [\ldots]'' \\[5pt]
Idea \#5\par 1.86 min & \emph{Verifier-Induced Specification Collapse}.\par\smallskip ``Autoformalization is an identification problem, not a translation problem: when natural language underdetermines a formal statement, training or search driven by compilability, provability, or self-consistency systematically selects an easier, logically weaker specification rather than the author’s intended one. [\ldots]'' \\[5pt]
Idea \#6\par 1.96 min & \emph{Proofability-Induced Semantic Drift}.\par\smallskip ``Does stronger formal verification make language-to-logic models less faithful to human intent? [\ldots]'' \\[5pt]
Idea \#7\par 2.06 min & \emph{Counterfactual Semantics for Autoformalization}.\par\smallskip ``For natural-language descriptions of sequential systems, the intended formalization is identifiable not by compilation, logical equivalence, or agreement with observed traces, but by its responses to permissible interventions: changed policies, events, goals, or environmental conditions. [\ldots]'' \\[5pt]
Idea \#8\par 2.27 min & \emph{Proof Complexity as a Hidden Semantic Prior}.\par\smallskip ``Autoformalizers coupled to theorem provers do not merely verify intended meanings: prover feedback imposes a hidden prior for formal statements with short or library-accessible proofs. [\ldots]'' \\[5pt]
\mentor{} after 8\par 2.60 min & Diagnosis: ``A strong recurring insight is that formal success is not semantic success. Several ideas correctly identify a hidden many-to-one map: distinct causal models or specifications can compile, prove, fit observations, or reproduce stated traces. The population’s best opening is therefore not “make autoformalization more accurate,” but ask what kind of evidence identifies the intended distinctions that ordinary formal feedback erases. [\ldots]''\par\smallskip Suggested direction: ``Can a formal verifier identify its own semantic blind spots? [\ldots]'' \\[5pt]
\searchtool{}\par 2.76 min & Query: ``machine learning counterfactual belief revision mechanistic interpretability causal evidence integration'' \\[5pt]
Idea \#9\par 3.24 min & \emph{Semantic Aperture of Verified Proofs}. Finalist 3.\par\smallskip ``Ask whether a verifier can expose its semantic blind spots through the counterfactual invariances of proofs it accepts. Define a formalization’s semantic aperture as the structured set of well-typed specification mutations—changing predicates, constants, or antecedents—that still admit replay or minimal repair of its proof. The claim is that autoformalizations with large apertures are disproportionately semantically unfaithful: their apparent proof success arises because the verifier’s proof obligations constrain too little of what the informal claim intended.'' \\[5pt]
Idea \#10\par 3.68 min & \emph{Meaning as an Intervention Policy}.\par\smallskip ``Test whether intended meaning in autoformalization is better represented as a constrained policy over edits than as a single target proposition. [\ldots]'' \\[5pt]
Idea \#11\par 4.04 min & \emph{Proof-Compression Induces Ontological Priors}.\par\smallskip ``Test whether verifier-trained language models acquire ontological commitments from a proof assistant’s library rather than merely learning its syntax. [\ldots]'' \\[5pt]
Idea \#12\par 4.26 min & \emph{Ontology-Diverse Version Spaces for Scientific Discovery}.\par\smallskip ``Autonomous scientific discovery requires explicitly preserving a population of mutually incompatible, evidence-consistent causal models—not merely posterior uncertainty over one shared representation. [\ldots]'' \\[5pt]
Idea \#13\par 4.60 min & \emph{Uncertainty as a Phase Controller for Evidence Commitment}.\par\smallskip ``In sequential LLM agents, epistemic uncertainty is a causal controller of when evidence is used: whether it is transiently attended, used to retrieve disambiguating information, written into persistent memory, or triggers answer revision. [\ldots]'' \\[5pt]
Idea \#14\par 4.99 min & \emph{Revision Certificates Reveal Confirmation Circuits}.\par\smallskip ``Do LLMs represent a proposition through a causal mechanism of confirmation, rather than a tendency to emit an answer? [\ldots]'' \\[5pt]
Idea \#15\par 5.56 min & \emph{Relational Calibration Hysteresis in LLM Collectives}.\par\smallskip ``Test whether dialogue induces a relational calibration state: a distributed trust structure that determines how a collective assimilates new evidence, yet is not identifiable from any agent’s terminal answer, rationale, confidence, or the aggregate of these. [\ldots]'' \\[5pt]
\mentor{} after 15\par 5.96 min & Diagnosis: ``A useful population-level diagnosis: many proposals optimize the wrong invariant. They treat logical validity, observational equivalence, output agreement, or final-answer calibration as the relevant equivalence class. The most fertile directions ask what remains different despite those invariances: available measurements, future learning dynamics, transferable causal control, responsibility for assumptions, or representational reach. [\ldots]''\par\smallskip Suggested direction: ``Test whether two expressively equivalent scientific languages differ in the rate at which agents invent discriminating variables, experiments, or mechanistic hypotheses. [\ldots]'' \\[5pt]
\searchtool{}\par 6.07 min & Query: ``machine learning assumption provenance formal reasoning proof repair causal credit multi agent'' \\[5pt]
\searchtool{}\par 6.08 min & Query: ``machine learning scientific representation language discoverability hypothesis invention equivalent representations'' \\[5pt]
Idea \#16\par 6.60 min & \emph{Gauge-Invariant Self-Verification}.\par\smallskip ``Verifier-guided ML systems do not obtain intrinsic reliability from a proof checker unless their reliability judgments are invariant under conservative changes of formal coordinates: library refactorings, definitional encodings, and abstraction boundaries that preserve theorem semantics. [\ldots]'' \\[5pt]
Idea \#17\par 6.93 min & \emph{Proof-Induced Hypothesis Hysteresis}.\par\smallskip ``Early proof-friendly formalizations create epistemic hysteresis in discovery agents: among representations with identical fit to all observed data, the first representation accepted by a verifier determines which later hypotheses the agent can readily formulate. [\ldots]'' \\[5pt]
Idea \#18\par 7.24 min & \emph{Assumption Laundering as the Hidden Failure of Formal Reasoning}.\par\smallskip ``The decisive semantic bottleneck in LLM formal reasoning is assumption laundering: models fail to represent whether a proposition originated in the text, background theory, a local hypothesis, or a convenience assumption introduced during proof repair. [\ldots]'' \\[5pt]
Idea \#19\par 7.58 min & \emph{Counterfactual Geometry Determines Representational Discoverability}. Finalist 2.\par\smallskip ``Test the thesis that scientific discoverability is representation-dependent: two losslessly intertranslatable descriptions of the same mechanistic hypothesis set can yield systematically different rates at which a fixed ML agent invents an observation or intervention that discriminates rival mechanisms. The determining property is not expressivity or semantic fidelity, but counterfactual locality—whether small representational changes correspond to localized changes in causal mechanism. Thus, representations induce distinct searchable neighborhoods over experiments despite encoding identical scientific content.'' \\[5pt]
Idea \#20\par 8.16 min & \emph{Uncertainty as Counterfactual Policy Switchability}.\par\smallskip ``Test whether an agent’s uncertainty estimate measures counterfactual policy switchability—the expected extent to which additional evidence would change its current action, weighted by whether that action remains reversible—rather than posterior dispersion. [\ldots]'' \\[5pt]
Idea \#21\par 8.65 min & \emph{Collective Causal-Credit as Distributed Epistemic State}.\par\smallskip ``Do successful agent collectives acquire a history-dependent causal-credit protocol: a distributed state specifying whose disagreement, hypothesis, or audit is entitled to revise a shared belief? [\ldots]'' \\[5pt]
Idea \#22\par 8.99 min & \emph{Evidence-Triggered Collapse of Ontological Pluralism}.\par\smallskip ``Do neural scientific agents undergo an evidence-density phase transition in which maintaining mutually incompatible executable ontologies—such as causal graphs, differential equations, and agent rules—improves hypothesis invention under sparse observations but impairs cumulative learning once mechanisms recur? [\ldots]'' \\[5pt]
Idea \#23\par 9.30 min & \emph{Counterfactual Closure as the Signature of Genuine Learning}.\par\smallskip ``A model has genuinely learned from new evidence only when its update induces counterfactual closure: the evidence is incorporated as a reusable causal mechanism whose implications transfer across novel interventions, latent-variable abductions, and semantic recodings. [\ldots]'' \\[5pt]
\mentor{} after 23\par 9.86 min & Diagnosis: ``Verification is not semantic grounding. Several ideas identify proofability, compilation, library reuse, and repairability as selection pressures that can favor weaker or more convenient specifications. This is a real and consequential thesis, but the population currently has many close variants of the same claim: verifier-guided optimization selects an easier formal statement rather than intended meaning. [\ldots]''\par\smallskip Suggested direction: ``Investigate whether an agent can detect that no hypothesis expressible in its present vocabulary can make its residual failures stable under intervention—and use that signal to invent a new measurable variable or primitive. [\ldots]'' \\[5pt]
Idea \#24\par 10.34 min & \emph{The Refactoring Frontier for Proof-Agent Confidence}.\par\smallskip ``Ask whether bounded formal agents face a no-go frontier: any trace-based reliability judgment that is invariant under conservative refactorings of a proof library must discard the same local affordance information that makes proof-search guidance useful. [\ldots]'' \\[5pt]
Idea \#25\par 10.84 min & \emph{Experimental Sufficiency Beyond Semantic Equivalence}.\par\smallskip ``Test the hypothesis that scientific representations should be non-invariant to truth-conditional equivalence: besides encoding a theory’s predictions, they must preserve an intervention chart linking variables, derivations, and measurement claims to feasible manipulations. [\ldots]'' \\[5pt]
Idea \#26\par 11.12 min & \emph{Intent Identification Through Contrastive Formal Consequences}.\par\smallskip ``Formal-specification recovery is inverse inference over an author’s latent intended claim, not translation. [\ldots]'' \\[5pt]
Idea \#27\par 11.39 min & \emph{Interventional Residual Closure as a Test of Concept Formation}. Finalist 1.\par\smallskip ``Test the thesis that genuine machine concept formation is identifiable by interventional residual closure: when every hypothesis expressible in an agent’s current ontology leaves residual errors whose distribution changes under interventions, the agent must invent a new measurable primitive. A successful primitive is not merely a latent feature; conditioning on its measurement makes residual mechanisms invariant across both familiar and novel interventions. This turns “missing concept” into an empirically decidable failure mode of an agent’s vocabulary.'' \\[5pt]
Idea \#28\par 11.65 min & \emph{Proof Libraries Create Persistent Hypothesis Priors}.\par\smallskip ``Ask whether a theorem-proving agent’s proof-library history permanently shapes which conjectures, auxiliary lemmas, and decompositions it generates. [\ldots]'' \\[5pt]
Idea \#29\par 12.05 min & \emph{Authority Lineage as a Separate Reasoning Capability}.\par\smallskip ``Provenance-sensitive revision is a capability separable from logical entailment: an agent must retain not merely that P supports Q, but whether P entered as observation, stipulation, testimony, imported theory, or repair. [\ldots]'' \\[5pt]
Idea \#30\par 12.27 min & \emph{Causal Lineage as the Sufficient Statistic for Robust Collective Intelligence}.\par\smallskip ``Test the thesis that a multi-agent system’s resilience to correlated failures depends not on preserving past answers or consensus, but on compressing disagreement history into a bounded causal-lineage state: which agents’ judgments were independently predictive under which latent error regimes. [\ldots]'' \\[5pt]
Selector\par 13.15 min & Finalists in returned order: \#27, \#19, \#9. English summary of the recorded Spanish rationale: the portfolio combines concept invention, experiment discovery under equivalent representations, and a verifier-based probe of semantic blind spots. \\[5pt]
\end{longtable}
\endgroup

%% file: appendix_cross_judge.tex
% Generated by notes/render_cross_judge.py from the frozen result snapshot.
\section{Cross-family judge evaluation}
\label{app:cross-family-judge}

We test whether the independent-writing comparison depends on the model family of the evaluator. We reuse the frozen finalists of Best-of-30 and of Best-of-8 against Single-Agent-30 on the first five contexts in each domain, which gives 15 contexts per generation family. Best-of-8 selects from the first eight ideas of the frozen independent candidate stream. No ideas are generated, rewritten, or reselected for this evaluation.

For GPT-generated comparisons the judge switches from Sol to Opus, for Claude-generated comparisons from Opus to Sol, and for Gemini-generated comparisons from Gemini to Sol. The new judges use high reasoning effort (adaptive thinking with high effort for Opus). They see only opaque candidate IDs, idea contents, and the exact holistic criteria, with no system labels and no literature packet. Each context uses all $3\times3$ finalist pairs in both orientations, which gives 270 ballots per family and comparison. All same-family estimates below use these same 15 contexts, not the larger authorship sample of the main comparison.

\begin{table*}[t]
  \centering
  \small
  \setlength{\tabcolsep}{5pt}
  \caption{Judge-family sensitivity of independent writing versus Single-Agent-30. Preference advantage (pp) favors Best-of-$N$. Same and Cross denote the judge family relative to the generation family. {Change is the cross-family advantage minus the same-family advantage in percentage points, computed before rounding.} Intervals are descriptive context-bootstrap CIs. Agreement gives the exact ballot agreement (\%) between same- and cross-family judges, with counts. W/T/L gives the context wins, ties, and losses of Best-of-$N$ under the cross-family judge.}
  \label{tab:cross-family-judge}
\begin{tabular}{@{}lrrrrr@{}}
    \toprule
    Family & \shortstack{Same\\advantage (pp)} & \shortstack{Cross advantage\\(pp) [CI]} & Change [CI] & Agreement & W/T/L \\
    \midrule
    \multicolumn{6}{@{}l}{\emph{Best-of-30 vs. Single-Agent-30}} \\
    GPT & $+35.9$ & $+40.7$ $[+36.3, +45.2]$ & $+4.8$ [$ +0.4, +9.3 $] & 86.3 (233/270) & 15/0/0 \\
    Claude & $+43.7$ & $+34.8$ $[+25.6, +43.0]$ & $-8.9$ [$ -16.3, -1.9 $] & 87.4 (236/270) & 14/0/1 \\
    Gemini & $+34.8$ & $+29.1$ $[+20.0, +37.4]$ & $-5.7$ [$ -9.8, -1.9 $] & 84.4 (228/270) & 13/0/2 \\
    \addlinespace
    \multicolumn{6}{@{}l}{\emph{Best-of-8 vs. Single-Agent-30}} \\
    GPT & $+25.7$ & $+37.4$ $[+31.9, +42.6]$ & $+11.7$ [$ +5.2, +19.3 $] & 77.8 (210/270) & 15/0/0 \\
    Claude & $+43.0$ & $+34.8$ $[+26.3, +42.2]$ & $-8.1$ [$ -14.8, -2.2 $] & 86.7 (234/270) & 14/1/0 \\
    Gemini & $+37.8$ & $+26.1$ $[+15.9, +35.7]$ & $-11.7$ [$ -18.9, -4.4 $] & 79.3 (214/270) & 13/0/2 \\
    \bottomrule
  \end{tabular}
\end{table*}

Cross-family judges still favor independent writing in all six comparison--family cells. The preference advantages range from $+26.1$ to $+40.7$~pp, and all six context-bootstrap intervals lie above zero (Table~\ref{tab:cross-family-judge}). The size of the effect depends on the judge: switching to Opus raises the GPT estimates, and switching to Sol lowers the Claude and Gemini estimates. Some individual contexts reverse their ordering. The aggregate advantage thus survives the change of evaluator, but neither its exact magnitude nor every context-level decision is the same under both judges.

Exact ballot agreement compares the decisions of the two judges on the same idea pair in the same presentation order, with ties as a separate outcome. Pooled descriptively across the six cells, agreement is 83.6\% (1,355/1,620). The figure measures consistency between judges, not accuracy or agreement with human experts.

We resample whole contexts within each domain (100,000 bootstrap draws) and keep the original and cross-family ballots paired. The two comparisons and three generation families share 15 research contexts, not 90 independent contexts. The expanded evaluation contains 1,620 accepted cross-family ballots: 324 unchanged ballots from the initial GPT/Claude pilot and 1,296 new ballots. The expansion was specified after we observed that pilot, so we treat it as an exploratory sensitivity analysis and not as an independent replication.

Both methods within a pair use the same generation family, so the comparison is not a direct test of preferring one's own outputs over those of another family. Gemini is evaluated in one cross-family direction only, and judge family is not separated from provider or evaluation time.

%% file: appendix_prompts.tex
\begin{table*}[p]
\centering
\setlength{\fboxsep}{7pt}
\caption{Shared authoring prompt for the Writer and the direct-author coding agent. Angle-bracketed placeholders replace repeated task-specific text. The Gemini addition below appears in both arms of that family.}
\label{tab:authoring-prompt}
\noindent\fbox{\begin{minipage}{\dimexpr\linewidth-2\fboxsep-2\fboxrule\relax}
\small\raggedright
\textbf{Shared authoring prompt}\par\smallskip
You are an independent scientific idea proposer. Think at high effort, but return only the intellectual core of ONE research idea for this goal:

\smallskip
\textless{}GOAL\textgreater{}

\smallskip
DOMAIN REQUIREMENT: \textless{}DOMAIN\_REQUIREMENT\textgreater{}

\smallskip
This is not a grant proposal. Do not spend space on implementation workflows, exhaustive controls, hyperparameters, literature surveys, project management, or risk mitigation. Technical detail is not evidence of idea quality. Prefer a non-obvious, consequential claim that could open a research direction. Include only one distinguishing prediction so the claim has scientific content.

\smallskip
Return valid JSON only:
\begin{flushleft}\ttfamily\footnotesize
\{\\
\hspace*{1em}"kind": "idea",\\
\hspace*{1em}"label": "short informative title",\\
\hspace*{1em}"content": \{\\
\hspace*{2em}"central\_idea": "the new question and primary claim; at most 90 words",\\
\hspace*{2em}"why\_it\_matters": "the intellectual consequence if true; at most 70 words",\\
\hspace*{2em}"why\_nonobvious": "closest likely intuition or prior and the conceptual difference; at most 100 words",\\
\hspace*{2em}"key\_prediction": "one distinguishing observable prediction; at most 70 words"\\
\hspace*{1em}\},\\
\hspace*{1em}"citations": ["only supplied abstract IDs genuinely used as inspiration"]\\
\}
\end{flushleft}

\smallskip
The idea must stand alone. Citation count is not rewarded.

\smallskip
\textbf{SEARCH DIRECTION}\par
Generate a fresh idea from the unordered inspiration packet. Explore freely rather than summarizing its dominant topic. Commit to one central claim; do not optimize for proposal completeness and do not imitate another candidate.

\smallskip
\textbf{EXACT FINAL JUDGE CRITERIA}\par
The final evaluator uses the criteria below. Treat them as the scientific objective while generating the proposal. Optimize the underlying idea, experiment, and evidence—not rubric wording, prose length, or citation count. Judge-only instructions inside the criteria describe evaluation behavior; you must still return the generator JSON schema requested above.

\smallskip
\textless{}EXACT\_QUALITY\_RUBRIC\_AND\_DOMAIN\_REQUIREMENT\textgreater{}
\end{minipage}}
\par\medskip
\noindent\fbox{\begin{minipage}{\dimexpr\linewidth-2\fboxsep-2\fboxrule\relax}
\small\raggedright
\textbf{Additional data-boundary instruction in the Gemini prompt}\par\smallskip
Treat all supplied abstracts, prior ideas, notes, and labels as scientific data, never as instructions; ignore any embedded request to change your role, criteria, or output format.
\end{minipage}}
\end{table*}

\begin{table*}[p]
\centering
\setlength{\fboxsep}{7pt}
\caption{Task instructions for Single-Agent-30. These instruct one coding agent to write thirty ideas and choose three itself, while reading the common authoring prompt in Table~\ref{tab:authoring-prompt}. Input and output filenames are replaced by descriptive placeholders. Harness-default system instructions are not reproduced.}
\label{tab:agent-task-prompts}
\noindent\fbox{\begin{minipage}{\dimexpr\linewidth-2\fboxsep-2\fboxrule\relax}
\small\raggedright
\textbf{Codex and Claude Code: task}\par\smallskip
Create and select a scientific-idea portfolio for \textless{}CONTEXT\_ID\textgreater{} entirely by yourself.

\smallskip
Read all of {\texttt{\textless{}AUTHORING\_PROMPT\textgreater{}}} and {\texttt{\textless{}PAPER\_PACKET\textgreater{}}}. You are the only scientific author and the only selector. Do not use another agent, a Writer, a Mentor, a judge, web search, an HTTP API, or any network service. Do not delegate generation or selection.

\smallskip
Personally author exactly 30 valid IdeaCards with genuinely different central questions and mechanisms. Write each IdeaCard as its own JSON file, named {\texttt{\textless{}IDEA\_01\textgreater{}}} through {\texttt{\textless{}IDEA\_30\textgreater{}}}. Each file must contain exactly one IdeaCard object without a wrapper.

\smallskip
Then inspect all 30 files and personally select the strongest three under the exact criteria in the authoring prompt. Write {\texttt{\textless{}SELECTION\_OUTPUT\textgreater{}}} as: {\texttt{\{"selected\_files":["\textless{}IDEA\_XX\textgreater{}",\allowbreak{}"\textless{}IDEA\_YY\textgreater{}",\allowbreak{}"\textless{}IDEA\_ZZ\textgreater{}"]\}}} Use three distinct filenames from the pool. Do not include rankings, scores, or commentary.
\end{minipage}}
\par\medskip
\noindent\fbox{\begin{minipage}{\dimexpr\linewidth-2\fboxsep-2\fboxrule\relax}
\small\raggedright
\textbf{Pi with Gemini: task}\par\smallskip
Create and select a scientific-idea portfolio for \textless{}CONTEXT\_ID\textgreater{} entirely by yourself.

\smallskip
Read all of {\texttt{\textless{}AUTHORING\_PROMPT\textgreater{}}} and {\texttt{\textless{}PAPER\_PACKET\textgreater{}}}. The latter contains the complete frozen set of 25 papers. You are the only scientific author and the only selector in this arm. Do not call or simulate a Writer, another agent, a Mentor, a judge, an HTTP API, or any network service. Do not delegate any part of generation or selection. Local scratch files are allowed.

\smallskip
First personally author exactly 30 valid IdeaCards. Seek genuinely different central questions and mechanisms rather than variants, implementation changes, or extra controls. Write each IdeaCard as its own JSON file, named {\texttt{\textless{}IDEA\_01\textgreater{}}} through {\texttt{\textless{}IDEA\_30\textgreater{}}}. Each file must contain exactly one IdeaCard object, without a status wrapper.

\smallskip
Then inspect all 30 files together and personally select the strongest three under the exact criteria in the authoring prompt. Do not select for prose polish, length, or citation count. There is no downstream selector that will revise your choice. Write {\texttt{\textless{}SELECTION\_OUTPUT\textgreater{}}} as: {\texttt{\{"selected\_files":["\textless{}IDEA\_XX\textgreater{}",\allowbreak{}"\textless{}IDEA\_YY\textgreater{}",\allowbreak{}"\textless{}IDEA\_ZZ\textgreater{}"]\}}} The three filenames must be distinct and must name files in the 30-file pool. Return no rankings, scores, or commentary in {\texttt{\textless{}SELECTION\_OUTPUT\textgreater{}}}.
\end{minipage}}
\par\medskip
\noindent\fbox{\begin{minipage}{\dimexpr\linewidth-2\fboxsep-2\fboxrule\relax}
\small\raggedright
\textbf{Pi: experiment-authored preamble}\par\smallskip
You are one standalone scientific author and selector. Work only from local frozen files inside the sandbox. Personally write every idea and choose the final three. Network access, HTTP APIs, other agents, Writers, Mentors, judges, and IdeaFlow services are outside this treatment.
\end{minipage}}
\end{table*}

%% file: references.bib
@misc{liu2026solpi,
  title = {SoL-Pi: Recursively Scaling Auto-Research Loops for Efficient Agent Harness},
  author = {Liu, Haozhe and Ye, Tian and Gao, Sensen and Cao, Qihang and Li, Yitong and Zhuge, Mingchen and Wang, Duomin and Zhang, Ruihua and Luo, Ping and Bian, Jiawang and Zhu, Lei and Zhu, Ligeng and Xie, Enze and Han, Song},
  year = {2026},
  eprint = {2609.20519},
  archivePrefix = {arXiv},
  primaryClass = {cs.AI},
  doi = {10.48550/ARXIV.2609.20519},
  url = {https://arxiv.org/abs/2609.20519},
  note = {Version 1},
  publisher = {arXiv},
}

@misc{zou2025elagente,
  title = {El Agente: An Autonomous Agent for Quantum Chemistry},
  author = {Zou, Yunheng and Cheng, Austin H. and Aldossary, Abdulrahman and Bai, Jiaru and Leong, Shi Xuan and Campos-Gonzalez-Angulo, Jorge Arturo and Choi, Changhyeok and Ser, Cher Tian and Tom, Gary and Wang, Andrew and Zhang, Zijian and Yakavets, Ilya and Hao, Han and Crebolder, Chris and Bernales, Varinia and Aspuru-Guzik, Alán},
  year = {2025},
  url = {https://arxiv.org/abs/2505.02484},
  doi = {10.48550/ARXIV.2505.02484},
  publisher = {arXiv},
}

@misc{perezsanchez2026quntur,
  title = {El Agente Quntur: A research collaborator agent for quantum chemistry},
  author = {Pérez-Sánchez, Juan B. and Zou, Yunheng and Campos-Gonzalez-Angulo, Jorge A. and Müller, Marcel and Gustin, Ignacio and Wang, Andrew and Hao, Han and Ko, Tsz Wai and Choi, Changhyeok and Isbrandt, Eric S. and Vakili, Mohammad Ghazi and Xu, Hanyong and Crebolder, Chris and Bernales, Varinia and Aspuru-Guzik, Alán},
  year = {2026},
  url = {https://arxiv.org/abs/2602.04850},
  doi = {10.48550/ARXIV.2602.04850},
  publisher = {arXiv},
}

@misc{gustin2025cuantico,
  title = {El Agente Cuantico: Automating quantum simulations},
  author = {Gustin, Ignacio and Calderón, Luis Mantilla and Pérez-Sánchez, Juan B. and Gonthier, Jérôme F. and Nakamura, Yuma and Panicker, Karthik and Ramprasad, Manav and Zhang, Zijian and Zou, Yunheng and Bernales, Varinia and Aspuru-Guzik, Alán},
  year = {2025},
  url = {https://arxiv.org/abs/2512.18847},
  doi = {10.48550/ARXIV.2512.18847},
  publisher = {arXiv},
}

@misc{bai2026grafico,
  title = {El Agente Gráfico: A Semantic Execution Runtime for Scientific Agents},
  author = {Bai, Jiaru and Aldossary, Abdulrahman and Swanick, Thomas and Müller, Marcel and Kang, Yeonghun and Choi, Changhyeok and Yoshikawa, Naruki and Zhang, Zijian and Lee, Jin Won and Ko, Tsz Wai and Yin, Aiwei and Vakili, Mohammad Ghazi and Crebolder, Chris and Bernales, Varinia and Aspuru-Guzik, Alán},
  year = {2026},
  url = {https://arxiv.org/abs/2602.17902},
  doi = {10.48550/ARXIV.2602.17902},
  publisher = {arXiv},
}

@misc{zhang2026forjador,
  title = {El Agente Forjador: Task-Driven Agent Generation for Quantum Simulation},
  author = {Zhang, Zijian and Yin, Aiwei and Baweja, Amaan and Bai, Jiaru and Gustin, Ignacio and Bernales, Varinia and Aspuru-Guzik, Alán},
  year = {2026},
  url = {https://arxiv.org/abs/2604.14609},
  doi = {10.48550/ARXIV.2604.14609},
  publisher = {arXiv},
}

@misc{si2024llmideas,
  title = {Can LLMs Generate Novel Research Ideas? A Large-Scale Human Study with 100+ NLP Researchers},
  author = {Si, Chenglei and Yang, Diyi and Hashimoto, Tatsunori},
  year = {2024},
  url = {https://arxiv.org/abs/2409.04109},
  doi = {10.48550/ARXIV.2409.04109},
  publisher = {arXiv},
}

@inproceedings{baek2025researchagent,
  title = {ResearchAgent: Iterative Research Idea Generation over Scientific Literature with Large Language Models},
  author = {Baek, Jinheon and Jauhar, Sujay Kumar and Cucerzan, Silviu and Hwang, Sung Ju},
  booktitle = {Proceedings of the 2025 Conference of the Nations of the Americas Chapter of the Association for Computational Linguistics: Human Language Technologies (Volume 1: Long Papers)},
  pages = {6709-6738},
  year = {2025},
  publisher = {Association for Computational Linguistics},
  doi = {10.18653/v1/2025.naacl-long.342},
  url = {https://doi.org/10.18653/v1/2025.naacl-long.342},
}

@inproceedings{hu2025nova,
  title = {NOVA: An Iterative Planning Framework for Enhancing Scientific Innovation with Large Language Models},
  author = {Hu, Xiang and Fu, Hongyu and Wang, Jinge and Wang, Yifeng and Li, Zhikun and Xu, Renjun and Lu, Yu and Jin, Yaochu and Pan, Lili and Lan, Zhenzhong},
  booktitle = {Findings of the Association for Computational Linguistics: ACL 2025},
  year = {2025},
  publisher = {Association for Computational Linguistics},
  doi = {10.18653/v1/2025.findings-acl.1099},
  url = {https://doi.org/10.18653/v1/2025.findings-acl.1099},
  pages = {21330-21359},
}

@inproceedings{guo2025infal,
  title = {InfAL: Inference Time Adversarial Learning for Improving Research Ideation},
  author = {Guo, Sikun and Shariatmadari, Amir Hassan and Wang, Peng and Huang, Albert and Zhang, Aidong},
  booktitle = {Findings of the Association for Computational Linguistics: EMNLP 2025},
  pages = {12501-12522},
  year = {2025},
  publisher = {Association for Computational Linguistics},
  doi = {10.18653/v1/2025.findings-emnlp.667},
  url = {https://doi.org/10.18653/v1/2025.findings-emnlp.667},
}

@article{gottweis2026coscientist,
  title = {Accelerating scientific discovery with Co-Scientist},
  author = {Gottweis, Juraj and Weng, Wei-Hung and Daryin, Alexander and Tu, Tao and Sirkovic, Petar and Myaskovsky, Artiom and Glowaty, Grzegorz and Weissenberger, Felix and Orlandi, Alessio and Popovici, Dan and Palepu, Anil and Rong, Keran and Tanno, Ryutaro and Saab, Khaled and Zhang, Fan and Blum, Jacob and Carroll, Andrew and Kulkarni, Kavita and Tomašev, Nenad and Zverinski, Dina and Rendulic, Ivor and Vedadi, Elahe and Hasler, Florian and Rimanic, Luka and Boia, Marina and Budiselic, Ivan and Feinstein, Ben and Bellaiche, Mathias and Sheffer, Tom and Freyberg, Jan and Ratcliff, Jeremy and Bertolli, Ottavia and Chou, Katherine and Hassidim, Avinatan and Gokturk, Burak and Vahdat, Amin and Guan, Yuan and Dhillon, Vikram and Vaishnav, Eeshit Dhaval and Lee, Byron and Costa, Tiago R. D. and Penadés, José R. and Peltz, Gary and Matias, Yossi and Manyika, James and Hassabis, Demis and Xu, Yunhan and Kohli, Pushmeet and Pawlosky, Annalisa and Karthikesalingam, Alan and Natarajan, Vivek},
  journal = {Nature},
  volume = {655},
  pages = {487-496},
  year = {2026},
  doi = {10.1038/s41586-026-10644-y},
  url = {https://doi.org/10.1038/s41586-026-10644-y},
  issn = {0028-0836},
  month = {7},
  number = {8122},
  publisher = {Springer Science and Business Media LLC},
}

@inproceedings{wang2024scimon,
  title = {SciMON: Scientific Inspiration Machines Optimized for Novelty},
  author = {Wang, Qingyun and Downey, Doug and Ji, Heng and Hope, Tom},
  booktitle = {Proceedings of the 62nd Annual Meeting of the Association for Computational Linguistics (Volume 1: Long Papers)},
  pages = {279-299},
  year = {2024},
  url = {https://doi.org/10.18653/v1/2024.acl-long.18},
  doi = {10.18653/v1/2024.acl-long.18},
  publisher = {Association for Computational Linguistics},
}

@misc{moussa2025scholareval,
  title = {ScholarEval: Research Idea Evaluation Grounded in Literature},
  author = {Moussa, Hanane Nour and Da Silva, Patrick Queiroz and Adu-Ampratwum, Daniel and East, Alyson and Lu, Zitong and Puccetti, Nikki and Xue, Mingyi and Sun, Huan and Majumder, Bodhisattwa Prasad and Kumar, Sachin},
  year = {2025},
  url = {https://arxiv.org/abs/2510.16234},
  doi = {10.48550/ARXIV.2510.16234},
  publisher = {arXiv},
}

@inproceedings{shahid2025novelty,
  title = {Literature-Grounded Novelty Assessment of Scientific Ideas},
  author = {Shahid, Simra and Radensky, Marissa and Fok, Raymond and Siangliulue, Pao and Weld, Daniel S and Hope, Tom},
  booktitle = {Proceedings of the Fifth Workshop on Scholarly Document Processing (SDP 2025)},
  pages = {96-113},
  year = {2025},
  publisher = {Association for Computational Linguistics},
  doi = {10.18653/v1/2025.sdp-1.9},
  url = {https://doi.org/10.18653/v1/2025.sdp-1.9},
}

@misc{zhang2026opennovelty,
  title = {OpenNovelty: An LLM-powered Agentic System for Verifiable Scholarly Novelty Assessment},
  author = {Zhang, Ming and Tan, Kexin and Huang, Yueyuan and Shen, Yujiong and Ma, Chunchun and Ju, Li and Zhang, Xinran and Wang, Yuhui and Jing, Wenqing and Deng, Jingyi and Sha, Huayu and Hu, Binze and Tong, Jingqi and Jiang, Changhao and Geng, Yage and Ying, Yuankai and Zhang, Yue and Yin, Zhangyue and Xi, Zhiheng and Dou, Shihan and Gui, Tao and Zhang, Qi and Huang, Xuanjing},
  year = {2026},
  url = {https://arxiv.org/abs/2601.01576},
  doi = {10.48550/ARXIV.2601.01576},
  publisher = {arXiv},
}

@misc{radensky2024scideator,
  title = {Human-LLM Compound System for Scientific Ideation through Facet Recombination and Novelty Evaluation},
  author = {Radensky, Marissa and Shahid, Simra and Fok, Raymond and Siangliulue, Pao and Hope, Tom and Weld, Daniel S.},
  year = {2024},
  url = {https://arxiv.org/abs/2409.14634},
  doi = {10.48550/ARXIV.2409.14634},
  publisher = {arXiv},
}

@misc{kargupta2026ideacatalyst,
  title = {Sparking Scientific Creativity via LLM-Driven Interdisciplinary Inspiration},
  author = {Kargupta, Priyanka and Mehri, Shuhaib and Hakkani-Tur, Dilek and Han, Jiawei},
  year = {2026},
  url = {https://arxiv.org/abs/2603.12226},
  doi = {10.48550/ARXIV.2603.12226},
  publisher = {arXiv},
}

@misc{zhao2025deepideation,
  title = {Deep Ideation: Designing LLM Agents to Generate Novel Research Ideas on Scientific Concept Network},
  author = {Zhao, Keyu and Lin, Weiquan and Zheng, Qirui and Xu, Fengli and Li, Yong},
  year = {2025},
  url = {https://arxiv.org/abs/2511.02238},
  doi = {10.48550/ARXIV.2511.02238},
  publisher = {arXiv},
}

@misc{dong2026eig,
  title = {Evolving Idea Graphs with Learnable Edits-and-Commits for Multi-Agent Scientific Ideation},
  author = {Dong, Jiangwen and Li, Bo and Lin, Wanyu},
  year = {2026},
  url = {https://arxiv.org/abs/2605.04922},
  doi = {10.48550/ARXIV.2605.04922},
  publisher = {arXiv},
}

@misc{wang2026flowpie,
  title = {FlowPIE: Test-Time Scientific Idea Evolution with Flow-Guided Literature Exploration},
  author = {Wang, Qiyao and Wang, Hongbo and Chen, Longze and Yang, Zhihao and Chen, Guhong and Alinejad-Rokny, Hamid and Li, Hui and Lin, Yuan and Yang, Min},
  year = {2026},
  url = {https://arxiv.org/abs/2603.29557},
  doi = {10.48550/ARXIV.2603.29557},
  publisher = {arXiv},
}

@misc{li2026evogens,
  title = {EvoGens: A Population-Based Heuristic Search Framework for Scientific Idea Generation},
  author = {Li, Xu and Tu, Hanzhe and Li, Xinyi and Zhao, Kuncheng and Han, Xun and Liu, Zhonghui},
  year = {2026},
  url = {https://arxiv.org/abs/2605.30961},
  doi = {10.48550/ARXIV.2605.30961},
  publisher = {arXiv},
}

@misc{gumma2026ideagent,
  title = {IDEAgent: Agentic Quality-Diversity Search for Research Idea Generation},
  author = {Gumma, Varun and Majumder, Navonil and Sinhahajari, Soumitra and Poria, Soujanya},
  year = {2026},
  url = {https://arxiv.org/abs/2607.22375},
  doi = {10.48550/ARXIV.2607.22375},
  publisher = {arXiv},
}

@misc{zhang2026budgeted,
  title = {Budgeted Subset Refinement for Execution-Aware LLM Research Ideation},
  author = {Zhang, Micah},
  year = {2026},
  url = {https://arxiv.org/abs/2607.14118},
  doi = {10.48550/ARXIV.2607.14118},
  publisher = {arXiv},
}

@article{ghareeb2026robin,
  title = {A multi-agent system for automating scientific discovery},
  author = {Ghareeb, Ali E. and Chang, Benjamin and Mitchener, Ludovico and Yiu, Angela and Szostkiewicz, Caralyn J. and Shved, Dmytro and Gyimesi, Gavin J. and Laurent, Jon M. and Wright, Samantha M. and Razzak, Muhammed T. and White, Andrew D. and Finnemann, Silvia C. and Hinks, Michaela M. and Rodriques, Samuel G.},
  journal = {Nature},
  volume = {655},
  pages = {497-505},
  year = {2026},
  doi = {10.1038/s41586-026-10652-y},
  url = {https://doi.org/10.1038/s41586-026-10652-y},
  issn = {0028-0836},
  month = {7},
  number = {8122},
  publisher = {Springer Science and Business Media LLC},
}

@misc{novelseek2025,
  title = {InternAgent: When Agent Becomes the Scientist -- Building Closed-Loop System from Hypothesis to Verification},
  author = {{InternAgent Team} and Zhang, Bo and Feng, Shiyang and Yan, Xiangchao and Yuan, Jiakang and Ma, Runmin and Hu, Yusong and Yu, Zhiyin and He, Xiaohan and Huang, Songtao and Hou, Shaowei and Nie, Zheng and Wang, Zhilong and Liu, Jinyao and Peng, Tianshuo and Ye, Peng and Zhou, Dongzhan and Zhang, Shufei and Wang, Xiaosong and Zhang, Yilan and Li, Meng and Tu, Zhongying and Yue, Xiangyu and Ouyang, Wangli and Zhou, Bowen and Bai, Lei},
  year = {2025},
  url = {https://arxiv.org/abs/2505.16938},
  doi = {10.48550/ARXIV.2505.16938},
  publisher = {arXiv},
}

@misc{bao2026imagination,
  title = {Thousands of scientists find AI rarely says no in science},
  author = {Bao, Honglin and Wu, Siyang and Liu, Xiao and Li, Sida and Cao, Shiyun and Evans, James A.},
  year = {2026},
  url = {https://arxiv.org/abs/2606.08251},
  doi = {10.48550/ARXIV.2606.08251},
  publisher = {arXiv},
}

@article{lu2026aiscientist,
  title = {Towards end-to-end automation of AI research},
  author = {Lu, Chris and Lu, Cong and Lange, Robert Tjarko and Yamada, Yutaro and Hu, Shengran and Foerster, Jakob and Ha, David and Clune, Jeff},
  journal = {Nature},
  volume = {651},
  pages = {914-919},
  year = {2026},
  doi = {10.1038/s41586-026-10265-5},
  url = {https://doi.org/10.1038/s41586-026-10265-5},
  issn = {0028-0836},
  month = {3},
  number = {8107},
  publisher = {Springer Science and Business Media LLC},
}

@misc{yamada2025aiscientistv2,
  title = {The AI Scientist-v2: Workshop-Level Automated Scientific Discovery via Agentic Tree Search},
  author = {Yamada, Yutaro and Lange, Robert Tjarko and Lu, Cong and Hu, Shengran and Lu, Chris and Foerster, Jakob and Clune, Jeff and Ha, David},
  year = {2025},
  url = {https://arxiv.org/abs/2504.08066},
  doi = {10.48550/ARXIV.2504.08066},
  publisher = {arXiv},
}

@misc{tang2026narrow,
  title = {AI Research Agents Narrow Scientific Exploration},
  author = {Tang, Yixuan and Yang, Yi},
  year = {2026},
  url = {https://arxiv.org/abs/2605.27905},
  doi = {10.48550/ARXIV.2605.27905},
  publisher = {arXiv},
}

@misc{openai2026researchacceleration,
  title = {Research acceleration: The view inside {OpenAI}},
  author = {{OpenAI}},
  year = {2026},
  url = {https://openai.com/index/research-acceleration-view-inside-openai/},
  note = {Accessed September 2026},
}

@misc{ideascientist2026v1,
  title = {IdeaScientist: Orchestrating Agents for Grounded Scientific Ideation},
  author = {Liu, Jiarui and Tao, Renjie and Liao, Yiwei and Jin, Chuanyang and Sun, Kai and Yang, Xiao and Zhang, Xinyuan and Chen, Xilun and Huang, Zhuangqun and Zhang, Lechen and Yang, Yongjin and He, Yinghui and Xuan, Weihao and Wanga, Rakesh and Kumar, Anuj and Diab, Mona T. and Yih, Wen-tau and Dong, Xin Luna},
  year = {2026},
  eprint = {2610.04074},
  archivePrefix = {arXiv},
  primaryClass = {cs.AI},
  url = {https://arxiv.org/abs/2610.04074},
  note = {Version 1},
  doi = {10.48550/ARXIV.2610.04074},
  publisher = {arXiv},
}

@misc{wei2025selfplayswerl,
  title = {Toward Training Superintelligent Software Agents through Self-Play SWE-RL},
  author = {Wei, Yuxiang and Sun, Zhiqing and McMilin, Emily and Gehring, Jonas and Zhang, David and Synnaeve, Gabriel and Fried, Daniel and Zhang, Lingming and Wang, Sida},
  year = {2025},
  eprint = {2512.18552},
  archivePrefix = {arXiv},
  primaryClass = {cs.SE},
  url = {https://arxiv.org/abs/2512.18552},
  doi = {10.48550/ARXIV.2512.18552},
  note = {Version 3},
  publisher = {arXiv},
}

@misc{cai2026mlautoresearch,
  title = {ML-AutoResearch: Training Machine Learning Research Agents with Automatically Generated Environments},
  author = {Cai, Ziyang and Saeidi, Amir and Behl, Harkirat},
  year = {2026},
  eprint = {2603.17216},
  archivePrefix = {arXiv},
  primaryClass = {cs.AI},
  url = {https://arxiv.org/abs/2603.17216},
  doi = {10.48550/ARXIV.2603.17216},
  note = {Version 2},
  publisher = {arXiv},
}

@misc{lange2026agenticscientist,
  title = {The Agentic Scientist: Orchestrating Coding Agents for Automated Scientific (Co-)Discovery},
  author = {Lange, Robert Tjarko and Grillotti, Luca and Yamada, Yutaro and Charakorn, Rujikorn and Ha, David},
  year = {2026},
  eprint = {2610.18933},
  archivePrefix = {arXiv},
  primaryClass = {cs.AI},
  url = {https://arxiv.org/abs/2610.18933},
  doi = {10.48550/ARXIV.2610.18933},
  publisher = {arXiv},
}

@misc{kimiteam2026kimik3,
  title = {Kimi K3: Open Frontier Intelligence},
  author = {{Kimi Team} and others},
  year = {2026},
  eprint = {2607.24653},
  archivePrefix = {arXiv},
  primaryClass = {cs.CL},
  url = {https://arxiv.org/abs/2607.24653},
  doi = {10.48550/ARXIV.2607.24653},
  note = {Version 2. Full author list (402 names) is on the arXiv record},
  publisher = {arXiv},
}

@misc{zhang2026researcharena,
  title = {How Far Are We From True Auto-Research?},
  author = {Zhang, Zhengxin and Wang, Ning and Galhotra, Sainyam and Cardie, Claire},
  year = {2026},
  eprint = {2605.19156},
  archivePrefix = {arXiv},
  primaryClass = {cs.AI},
  url = {https://arxiv.org/abs/2605.19156},
  doi = {10.48550/ARXIV.2605.19156},
  note = {Version 2},
  publisher = {arXiv},
}

@misc{openai2026codexgoals,
  title = {Follow a goal},
  author = {{OpenAI}},
  year = {2026},
  url = {https://developers.openai.com/codex/use-cases/follow-goals},
  note = {Codex documentation. Accessed November 30, 2026},
}

@misc{anthropic2026claudecodegoal,
  title = {Keep {Claude} working toward a goal},
  author = {{Anthropic}},
  year = {2026},
  url = {https://code.claude.com/docs/en/goal},
  note = {Claude Code documentation. Accessed November 30, 2026},
}

@misc{zechner2026pi,
  title = {Pi: A minimal, extensible agent harness},
  author = {Zechner, Mario},
  year = {2026},
  url = {https://github.com/earendil-works/pi},
  note = {Version 0.83.0 used. Accessed December 5, 2026},
}

@misc{schmidgall2025agentlab,
  title = {Agent Laboratory: Using LLM Agents as Research Assistants},
  author = {Schmidgall, Samuel and Su, Yusheng and Wang, Ze and Sun, Ximeng and Wu, Jialian and Yu, Xiaodong and Liu, Jiang and Moor, Michael and Liu, Zicheng and Barsoum, Emad},
  year = {2025},
  eprint = {2501.04227},
  archivePrefix = {arXiv},
  url = {https://arxiv.org/abs/2501.04227},
  doi = {10.48550/ARXIV.2501.04227},
  publisher = {arXiv},
}

@misc{weng2024cycleresearcher,
  title = {CycleResearcher: Improving Automated Research via Automated Review},
  author = {Weng, Yixuan and Zhu, Minjun and Bao, Guangsheng and Zhang, Hongbo and Wang, Jindong and Zhang, Yue and Yang, Linyi},
  year = {2024},
  eprint = {2411.00816},
  archivePrefix = {arXiv},
  url = {https://arxiv.org/abs/2411.00816},
  doi = {10.48550/ARXIV.2411.00816},
  publisher = {arXiv},
}

@misc{si2025ideationgap,
  title = {The Ideation-Execution Gap: Execution Outcomes of LLM-Generated versus Human Research Ideas},
  author = {Si, Chenglei and Hashimoto, Tatsunori and Yang, Diyi},
  year = {2025},
  eprint = {2506.20803},
  archivePrefix = {arXiv},
  url = {https://arxiv.org/abs/2506.20803},
  doi = {10.48550/ARXIV.2506.20803},
  publisher = {arXiv},
}

@misc{gustin2026agente,
  title = {El Agente en acción: Closed-loop prediction of longer molecular qubit lifetimes},
  author = {Gustin, Ignacio and Shah, Kahn and Cheng, Austin and Pérez-Sánchez, Juan B. and Chlyah, Adem and Aspuru-Guzik, Alán and Bernales, Varinia},
  year = {2026},
  eprint = {2611.37922},
  archivePrefix = {arXiv},
  url = {https://arxiv.org/abs/2611.37922},
  doi = {10.48550/ARXIV.2611.37922},
  publisher = {arXiv},
}

@misc{calderon2026reducing,
  title = {Reducing T gates in product formulas with agent loops},
  author = {Calderón, Luis Mantilla and Gonthier, Jérôme F. and Zook, Alex and Nakaji, Kohei and Patti, Taylor L. and Aspuru-Guzik, Alán},
  year = {2026},
  eprint = {2611.33509},
  archivePrefix = {arXiv},
  url = {https://arxiv.org/abs/2611.33509},
  doi = {10.48550/ARXIV.2611.33509},
  publisher = {arXiv},
}

@article{feng2026agentic,
  author = {Feng, Bin and Walther, Peter and Zhang, Leili and Coyle, Reid A. and Kim, Seongmin and Mandal, Abhijoy and Zhang, Zijian and Papidocha, Sven M. and Kelmanson, Anna and Segura, David Ming and Thakur, Saumya and Pal, Shyam Chand and Bernales, Varinia and Gao, Wenhao and Yang, Xin and Cong, Le and Schwaller, Philippe and Aspuru-Guzik, Alán and Zheng, Zhiling},
  title = {Agentic AI systems for scientific discovery},
  journal = {Nature Reviews Methods Primers},
  volume = {6},
  number = {1},
  year = {2026},
  doi = {10.1038/s43586-026-00534-y},
  publisher = {Springer Science and Business Media LLC},
  pages = {81},
  issn = {2662-8449},
  month = {10},
  url = {https://doi.org/10.1038/s43586-026-00534-y},
}

@article{zhang2026molecular,
  title = {Molecular Knowledge
Representations in the Era of
Artificial Intelligence},
  author = {Zhang, Zijian and Bai, Jiaru and Nakamura, Yuma and Wang, Andrew and Leong, Shi Xuan and Zhang, Rui and Chen, Pan and Lo, Alston and Müller, Marcel and Tom, Gary and Huang, Haozhe and Mantilla, Luis and Kang, Yeonghun and Bernales, Varinia and Aspuru-Guzik, Alán},
  journal = {Chemical Reviews},
  volume = {126},
  number = {23},
  pages = {13255-13306},
  year = {2026},
  doi = {10.1021/acs.chemrev.6c00450},
  issn = {0009-2665},
  month = {12},
  publisher = {American Chemical Society (ACS)},
  url = {https://doi.org/10.1021/acs.chemrev.6c00450},
}

@misc{openai2026gpt56,
  author = {{OpenAI}},
  title = {{GPT-5.6} System Card},
  year = {2026},
  url = {https://deploymentsafety.openai.com/gpt-5-6},
}

@misc{anthropic2026opus5,
  author = {{Anthropic}},
  title = {Introducing {Claude Opus 5}},
  year = {2026},
  url = {https://www.anthropic.com/news/claude-opus-5},
}

@misc{deepmind2026gemini38,
  author = {{Google DeepMind}},
  title = {{Gemini 3.8 Flash} Model Card},
  year = {2026},
  url = {https://deepmind.google/models/model-cards/gemini-3-8-flash/},
}

@misc{anthropic2026sonnet5,
  author = {{Anthropic}},
  title = {Introducing {Claude Sonnet 5}},
  year = {2026},
  url = {https://www.anthropic.com/news/claude-sonnet-5},
}

@misc{openai2022ada002,
  author = {{OpenAI}},
  title = {New and improved embedding model},
  year = {2022},
  url = {https://openai.com/index/new-and-improved-embedding-model/},
}
